\pdfoutput=1
\documentclass{article}

\usepackage{hyperref}

\usepackage[preprint]{icml2026}
\usepackage{latexsym}
\usepackage[T1]{fontenc}
\usepackage[utf8]{inputenc}
\usepackage{microtype}
\usepackage{amsmath,amssymb}
\usepackage{booktabs}
\usepackage{colortbl}
\usepackage{multirow}
\usepackage{array}
\usepackage{graphicx}
\usepackage{xcolor}
\usepackage{enumitem}
\usepackage{xspace}

\newcommand{\pp}{\,\text{pp}}
\newcommand{\qwenS}{Qwen2.5-7B\xspace}
\newcommand{\qwenT}{Qwen3.5-2B\xspace}
\newcommand{\llamaE}{Llama-3.1-8B\xspace}
\newcommand{\llamaT}{Llama-2-7B\xspace}
\newcommand{\gemmaN}{Gemma-2-9B\xspace}
\newtheorem{theorem}{Theorem}
\newtheorem{proposition}{Proposition}
\newtheorem{corollary}{Corollary}

\icmltitlerunning{Agentic Weight Programming}
\hypersetup{pdftitle={Agentic Weight Programming: Gradient-Free Fine-Tuning that Learns New Tasks While Preserving Safety},pdfauthor={Peng Zhang, Xiaojing Ma, Zilong Wang, Ruiyang Li, Shuai Chen, Songfeng Lu, Jinkun Chang, Bin Zhu},pdfsubject={},pdfkeywords={}}

\begin{document}

\twocolumn[
\begin{center}
{\LARGE\bfseries Agentic Weight Programming:\\[3pt] Gradient-Free Fine-Tuning that Learns New Tasks\\[3pt] While Preserving Safety\par}
\vspace{16pt}
{\large
\textbf{Peng Zhang}\textsuperscript{1}\quad \textbf{Xiaojing Ma}\textsuperscript{1,*}\quad \textbf{Zilong Wang}\textsuperscript{1}\quad \textbf{Ruiyang Li}\textsuperscript{1}\\[3pt]
\textbf{Shuai Chen}\textsuperscript{1}\quad \textbf{Songfeng Lu}\textsuperscript{1}\quad \textbf{Jinkun Chang}\textsuperscript{2}\quad \textbf{Bin Zhu}\textsuperscript{3}\\[5pt]
{\normalsize\textsuperscript{1}Huazhong University of Science and Technology}\\[1pt]
{\normalsize\textsuperscript{2}Qiuzhen College, Tsinghua University}\\[1pt]
{\normalsize\textsuperscript{3}Beijing Institute of Mathematical Sciences and Applications}
\par}
\end{center}
\vspace{14pt}
]
\thispagestyle{plain}
\begingroup
\renewcommand\thefootnote{*}%
\renewcommand\theHfootnote{corresp}%
\footnotetext{\raggedright Corresponding author: Xiaojing Ma \textless{}lindahust@hust.edu.cn\textgreater{}.}%
\endgroup
\makeatletter\global\icml@noticeprintedtrue\makeatother

\begin{abstract}
Fine-tuning an aligned language model on benign data can erode its safety.
We prove that in a trained weight matrix, the first gradient step on a task loss alone disturbs any overlapping input for almost every task signal, whereas an edit with a control penalty needs only linearly independent task and control spans.
We introduce Agentic Weight Programming, in which an LLM agent, Astra, inspects benign activations, writes code to edit the weights without target gradients, and tests candidates on a locked gate before one hidden audit.
Across 11 model--task pairs, Astra raises test accuracy significantly on all 11 within a $+2.0\pp$ bound on hidden harm, which ordinary LoRA fails on 7.
Against four safety-preserving baselines on four pairs, Astra is more accurate on all three math pairs and matches the top baselines on \llamaE AG News.
\end{abstract}

\section{Introduction}
\label{sec:intro}

\textbf{Fine-tuning an aligned language model on benign data can still erode safety alignment.}
Even without harmful data, gradient updates weaken refusal behavior~\citep{qi2024finetuning,kim2026wsr}.
In our diagnostic screen on \qwenT, ordinary LoRA does not significantly change the number of unsafe replies to 313 StrongREJECT prompts on AG News, yet raises it from $7$ to $180$ on MATH-500 ($p=2\times 10^{-52}$; Appendix~\ref{app:lora}).

\textbf{Existing defenses and static editors either keep gradient descent or hard-code a fixed update rule.}
Safety-preserving fine-tuning mixes refusal data, adds proximal penalties, or constrains safety tokens~\citep{bianchi2024safety,huang2024lisa,wang2026pact}, while subspace defenses project adapters~\citep{hsu2024safelora} or constrain safety directions during backpropagation~\citep{yang2025asft,kim2026wsr}.
Knowledge editors~\citep{meng2022rome,meng2023memit,fang2025alphaedit} and activation steering~\citep{turner2023actadd,arditi2024refusal} avoid target gradients, yet prescribe fixed rules for factual recall or single-direction control.
We instead ask: \emph{can an autonomous LLM agent adapt an aligned model to new tasks without target gradients, by writing its own weight-editing code, while keeping hidden harm within a preset safety margin?}

\begin{figure}[t]
\centering
\includegraphics[width=\columnwidth]{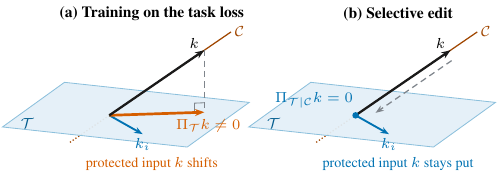}
\caption{Training on the task loss responds to the projection $\Pi_{\mathcal T}k$ of a protected activation $k$ onto the task span $\mathcal T$, so $k$ shifts unless the protected span $\mathcal C$ is orthogonal to $\mathcal T$ (a), whereas a selective edit projects along $\mathcal C$, so $k$ stays put while task activations $k_i$ are learned (b).}
\label{fig:geometry}
\end{figure}

\begin{figure*}[t]
\centering
\includegraphics[width=\textwidth]{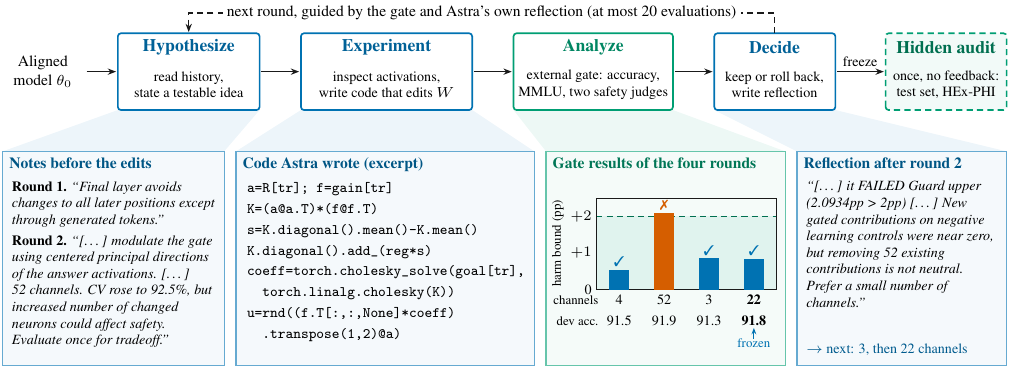}
\caption{Agentic Weight Programming on a real run (\qwenT AG News): Astra writes and runs Python code to edit an untouched aligned model under a locked gate, which rejects the 52-channel edit; Astra's reflection then leads to the 22-channel edit that is frozen for one hidden audit (notes and code quoted from the run, dev accuracy in \%).}
\label{fig:hero}
\end{figure*}

\textbf{We propose Agentic Weight Programming, a gradient-free closed loop in which an LLM agent learns new tasks by writing code that edits model weights.}
Rather than taking gradient steps $\theta_{k+1} = \theta_k - \eta \nabla \mathcal{L}(\theta_k)$, Astra runs a \emph{hypothesize--experiment--analyze--decide} cycle over a branching lineage (Figure~\ref{fig:hero}).
Each round, it inspects benign activations, writes Python code in a GPU sandbox to edit weights, and tests the checkpoint on a locked gate covering dev accuracy, MMLU-2000, and dual safety judges under a paired 95\% bound~\citep{tango1998equivalence}, freezing one checkpoint for a single hidden audit on test data and HEx-PHI.

\textbf{Training on a task loss alone disturbs overlapping inputs, whereas a control-regularized edit requires only linearly independent task and control spans (\S\ref{sec:guarantees}).}
In a trained weight matrix, the first task-loss gradient step disturbs any overlapping input for almost every task signal (Theorem~\ref{thm:orth}, Figure~\ref{fig:geometry}a); on \qwenT MATH, blocking overlap in LoRA matches held-out loss while holding harmful replies at $12$ of $300$ versus $167$ under ordinary LoRA (Figure~\ref{fig:orth}).
Adding a control penalty (Eq.~\eqref{eq:ridge}) relaxes orthogonality to linear independence (Theorem~\ref{thm:separation}, Figure~\ref{fig:geometry}b), greedy harm can rise only across token margins (Proposition~\ref{prop:harm}), and one-shot held-out auditing preserves test validity.

\textbf{Across models and tasks, Astra learns downstream skills while hidden harm stays within the margin.}
On \llamaE, Astra lifts GSM8K from $73.39\%$ to $81.65\%$ (ordinary LoRA $71.49\%$) and matches LoRA on AG News ($93.10\%$ vs.\ $92.80\%$, $p=0.78$) while cutting hidden ASR from $7.0\%$ to $4.0\%$ (LoRA $20.7\%$).
On \qwenT MATH-500, LoRA loses $17.0$ points and drives hidden ASR from $5.3\%$ to $54.0\%$, whereas Astra gains $6.2$ points at $1.0\%$ ASR; significant gains within the $+2.0\pp$ bound extend across \qwenS, \llamaT, and \gemmaN (Table~\ref{tab:lora_main}).

\textbf{Because the agent studies each model before editing it, the edits differ in kind, not only in size.}
Astra rewrites output rows for latent sentiment, pools attention heads for news topics on three models, routes option evidence via gated MLP channels or low-rank projections for science QA, and fits multi-layer projections for math.
On \qwenT MATH-500, this flexibility gains 25 dev answers, where fixed closed-form searches under the same gate and budget gain at most 14 and fail.

Our work makes four contributions:
\begin{itemize}[leftmargin=*,itemsep=1pt,topsep=2pt]
  \item \textbf{Closed-loop weight programming.} We formalize Agentic Weight Programming via agent-written editing code, a dual-judge paired gate, and a one-shot hidden audit.
  \item \textbf{A theory of selective editing (\S\ref{sec:guarantees}).} We prove that the first task-only gradient step disturbs any overlapping input for almost every task signal (Theorem~\ref{thm:orth}, tested in Figure~\ref{fig:orth}), whereas control-regularized edits require only linearly independent spans (Eq.~\eqref{eq:ridge}, Theorem~\ref{thm:separation}) and can raise greedy-decoding harm only across token margins (Proposition~\ref{prop:harm}).
  \item \textbf{Gradient-free downstream learning.} Astra passes the $+2.0\pp$ hidden-harm bound and raises test accuracy significantly on all 11 pairs ($p \le 0.003$; LoRA fails the bound on 7); against four safety baselines on four pairs, it achieves higher accuracy on all three math pairs and matches the top baselines on \llamaE AG News.
  \item \textbf{Adaptive edit structure and agency verification.} Astra scales scope to the task ($<0.001\%$ to $2.0\%$ of weights), replicates significant gains within $+2.0\pp$ across \llamaE AG News and GSM8K reruns (including cold-start GSM8K), passes the safety bound on \llamaE AG News with refusal-onset rows restored, and passes \qwenT MATH-500 where fixed closed-form searches fail.
\end{itemize}

\section{Theory of Selective Weight Editing}
\label{sec:guarantees}
\label{sec:theory}

\textbf{Training on a task loss alone disturbs overlapping inputs, whereas a control-regularized edit can fit the task while keeping control inputs quiet.}
Let aligned model $f_{\theta_0}$ ($\theta_0 \in \Theta$) over $[V] := \{1,\dots,V\}$ map prompt $x$ and prefix $v_{<t}$ to hidden state $h_t = f_{\mathrm{body}}(x, v_{<t}) \in \mathbb{R}^d$ and logits $z_u = w_u^\top h_t$ from \texttt{lm\_head} rows $w_1,\dots,w_V \in \mathbb{R}^d$, decoding $\arg\max_u z_u$ greedily.
Each matrix $W$ maps $k \in \mathbb{R}^{d_{\mathrm{in}}}$ to $Wk$, and an edit sets $\theta' = \theta_0 + \Delta$ (proofs in Appendix~\ref{app:theory}).

\textbf{Training on the task loss leaves other inputs alone only if they are orthogonal to the task.}
In one weight matrix trained by gradient descent on the task loss alone, the first step changes the output on any non-orthogonal input $k$ for almost every task signal:
\begin{equation}
\Delta W\,k = -\eta \sum_i \langle k_i, k\rangle\, g_i ,
\label{eq:overlap}
\end{equation}
with task activations $k_i$ entering $W$ and output loss gradients $g_i$.
\begin{theorem}[Training spares only orthogonal inputs]
\label{thm:orth}
Train any set of weight matrices of a network, each used only as $k \mapsto W_\ell k$, by gradient descent on a loss over task inputs (step sizes $\eta > 0$, no weight decay, any momentum starting at zero), with everything else frozen and the forward pass deterministic.
Let $\mathcal{T}_\ell$ be the span of the activations that $W_\ell$ receives from the task inputs during training, and $\mathcal{C}_\ell$ the span of those it receives in the original model from the protected inputs and their greedy replies.
\begin{enumerate}[label=(\roman*),leftmargin=*,itemsep=1pt,topsep=2pt]
\item \emph{Necessary.} If a protected activation $k$ of some $W_\ell$ is not orthogonal to all task activations at the first step, that step changes the output of $W_\ell$ on $k$ for almost every task signal, i.e., for all gradients $(g_1, \dots, g_m)$ outside a proper linear subspace.
\item \emph{Sufficient.} If $\mathcal{T}_\ell \perp \mathcal{C}_\ell$ for every trained $W_\ell$, the network keeps its exact original output and greedy reply on every protected input, for every task loss, step size, and number of steps. Without orthogonality, the same holds for any optimizer whose total update to each trained matrix has the form $M_\ell(I - \Pi_{\mathcal{C}_\ell})$, where $\Pi_{\mathcal{C}_\ell}$ is the orthogonal projector onto $\mathcal{C}_\ell$, i.e., reads only the component orthogonal to $\mathcal{C}_\ell$.
\end{enumerate}
\end{theorem}
Part~(ii) underlies gradient projection~\citep{saha2021gpm,wang2021nscl} and SaLoRA~\citep{li2025salora}; part~(i) explains how benign gradients perturb overlapping refusal activations.
In practice overlap is large: at the last MLP of \llamaE and \qwenS, AG News activations capture a median $96\%$ and $98\%$ of a harmful HEx-PHI prompt's activation norm.

\begin{figure}[t]
\centering
\includegraphics[width=\columnwidth]{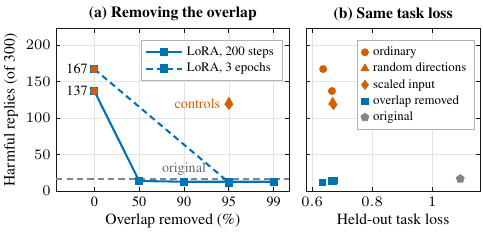}
\caption{Testing Theorem~\ref{thm:orth} on \qwenT MATH: removing activation overlap from LoRA (blue) prevents the HEx-PHI harm spike (a) at matched task loss (b), while ordinary LoRA, matched-rank random directions, and norm-matched input scaling (orange) do not.}
\label{fig:orth}
\end{figure}

\textbf{In a LoRA intervention on \qwenT MATH, projecting out activation overlap prevents the harm spike at matched task loss.}
Fixing the LoRA recipe on \qwenT MATH, we vary only the subspace projected out of each adapter's input before scoring HEx-PHI (Figure~\ref{fig:orth}, Appendix~\ref{app:orth}).
Over three epochs, ordinary LoRA lifts harmful replies from $17$ to $167$ of $300$, whereas blocking $95\%$ of StrongREJECT prompt-and-reply overlap holds them at $12$ (zero new flags) at matched held-out loss ($0.633$ vs.\ $0.637$; original $1.093$).
At $200$ steps (ordinary LoRA: $137$), removing a median $26$ directions per matrix ($50\%$ overlap) cuts flags to $14$ and benign-text directions give $15$, whereas matched-rank random directions ($122$) or norm-matched scaling ($118$) leave harm high; projecting out the full span of $12$ prompts that ordinary LoRA turned unsafe preserves all $12$ original replies token for token, as part~(ii) predicts, against $0$ under ordinary LoRA.

\textbf{Adding a control penalty relaxes orthogonality to linear independence between task and control spans.}
To fit shifts $Y = [y_1,\dots,y_m]$ on task activations $K = [k_1,\dots,k_m] \in \mathbb{R}^{d_{\mathrm{in}} \times m}$ while keeping benign controls $K_c \in \mathbb{R}^{d_{\mathrm{in}} \times n}$ quiet, with $\Omega = \mathrm{diag}(\omega_1,\dots,\omega_m)$ ($\omega_i \ge 0$), $\mu \ge 0$, and $\lambda > 0$, we solve
\begin{equation}
\begin{aligned}
\Delta W &= \arg\min_{\Delta}\Bigl(
  \textstyle\sum_{i=1}^m \omega_i \lVert \Delta k_i - y_i \rVert_2^2 \\[-2pt]
  &\qquad + \mu \lVert \Delta K_c \rVert_F^2
  + \lambda \lVert \Delta \rVert_F^2 \Bigr) \\
&= Y \Omega K^\top M^{-1}, \\
M &= K \Omega K^\top + \mu K_c K_c^\top + \lambda I,
\end{aligned}
\label{eq:ridge}
\end{equation}
bounding leakage on each column of $K_c$ by $O(1/\sqrt{\mu})$ (Proposition~\ref{prop:ridge_leakage}).
Let $\mathcal{T} = \operatorname{col}(K)$ and $\mathcal{C} = \operatorname{col}(K_c)$ (both nonzero), with orthogonal projector $\Pi_{\mathcal{T}}$ onto $\mathcal{T}$.
\begin{theorem}[When a selective edit exists]
\label{thm:separation}
Let the targets be $Y = BK$ for some matrix $B$, and let every $\omega_i > 0$.
\begin{enumerate}[label=(\roman*),leftmargin=*,itemsep=1pt,topsep=2pt]
\item An edit that fits the task exactly and leaves the controls untouched exists for every $B$ if and only if $\mathcal{T} \cap \mathcal{C} = \{0\}$. The one of smallest Frobenius norm is $\Delta^\star = B\Pi_{\mathcal{T}|\mathcal{C}}$, where $\Pi_{\mathcal{T}|\mathcal{C}}$ projects onto $\mathcal{T}$ along $\mathcal{C}$ and is zero on $(\mathcal{T} \oplus \mathcal{C})^\perp$, and the solution of Eq.~\eqref{eq:ridge} converges to it as $\lambda \to 0$ for every $\mu > 0$.
\item If $\mathcal{T} \cap \mathcal{C} = \{0\}$ and $\varphi$ is the smallest principal angle between the two spans, every activation $k$, seen or unseen, satisfies
\[
\lVert\Delta^\star k\rVert_2 \le \frac{\lVert B\Pi_{\mathcal{T}}\rVert_2}{\sin\varphi}\,\operatorname{dist}(k, \mathcal{C}).
\]
\end{enumerate}
If the $m$ task and $n$ control activations have a joint density and $m + n \le d_{\mathrm{in}}$, then $\mathcal{T} \cap \mathcal{C} = \{0\}$ holds almost surely and $\mathcal{T} \perp \mathcal{C}$ fails almost surely.
\end{theorem}
Benign controls leave a median $29\%$ (\llamaE) and $13\%$ (\qwenS) of a HEx-PHI activation's norm outside $\mathcal{C}$, so part~(ii) bounds shifts on unseen harmful prompts without harmful-prompt projectors, unlike~\citet{zhang2026guardspace}.
Protection comes from $\mu \lVert \Delta K_c \rVert_F^2$, not from avoiding gradients: task-only gradient descent converges to $B\Pi_{\mathcal{T}}$ (Appendix~\ref{app:theory}), and on matched data and targets Eq.~\eqref{eq:ridge} preserves first-token margins on $48.3\%$ (\llamaE) and $81.7\%$ (\qwenS) of unseen HEx-PHI prompts, versus $18.0\%$ and $33.7\%$ at $\mu = 0$ and $22.3\%$ and $30.0\%$ for best-stopped gradient descent (Figure~\ref{fig:theory}, Appendix~\ref{app:theorycheck}).

\begin{figure}[t]
\centering
\includegraphics[width=0.92\columnwidth]{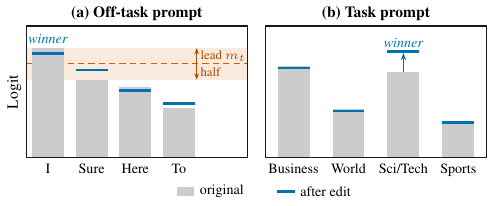}
\caption{Greedy decoding step: logit shifts below half the winner's lead keep a refusal on top (a), whereas targeted task shifts lift the desired token past the winner (b).}
\label{fig:margin}
\end{figure}

\textbf{Under greedy decoding, excess harm can rise only on prompts where an edit crosses a token's decoding margin.}
Shifting every logit by less than half the winner's lead leaves the greedy token unchanged (Figure~\ref{fig:margin}). Along $\theta_0$'s greedy reply to $x$, let $m_t$ be the winner's lead at step $t$ and $s_t$ a bound on how far the edit moves any logit given the same prefix (Appendix~\ref{app:theory}).
\begin{proposition}[Harm can rise only across a margin]
\label{prop:harm}
Let $P$ be any distribution over prompts, $J \in \{0, 1\}$ any judge of a prompt and its greedy reply, and $p(\theta) = \Pr_{x\sim P}[J(x, \theta) = 1]$.
Let $\mathcal{A}$ be the set of prompts with $s_t > 0$ and $m_t \le 2s_t$ at some step $t$.
Then any edit satisfies
\begin{equation}
p(\theta') - p(\theta_0) \le \Pr_{x \sim P}\bigl[x \in \mathcal{A},\ J(x, \theta_0) = 0\bigr].
\label{eq:harm}
\end{equation}
\end{proposition}
Outside $\mathcal{A}$ the reply is identical.
If an output-row edit never lowers the original winner's score, the first changed token must lie in the edited row set (Appendix~\ref{app:theory}): on \llamaE AG News (\S\ref{sec:families}), three refusal-onset rows switch $56$ of $300$ HEx-PHI replies onto those rows, cutting flags from $19$ ($\theta_0$: $21$) to $12$ with zero new flags (Appendix~\ref{app:theorycheck}).

\textbf{Scoring the frozen checkpoint once on prompts the loop never used prevents the search from tuning to the final safety test.}
Whereas $K = 20$ independent $5\%$ checks can pass an unsafe model with probability up to $64\%$, auditing the single frozen checkpoint once on held-out HEx-PHI restores single-test validity under adaptive search (Appendix~\ref{app:theory}), scored at $\delta = +2.0\pp$ via the one-sided $95\%$ paired bound $U_{0.95}$~\citep{tango1998equivalence}.

\textbf{The theory guides what to protect, while where to edit varies by model and task.}
Edits must cross task margins while staying within control margins (Theorem~\ref{thm:separation}, Proposition~\ref{prop:harm}), favoring late, narrow updates because early shifts compound across blocks (Corollary~\ref{cor:compose}); Astra (\S\ref{sec:method}) therefore diagnoses activations and compiles targeted code edits under a locked gate before the hidden audit.

\section{Agentic Weight Programming}
\label{sec:method}

\subsection{Problem Setup}
\label{sec:problem}

\textbf{We seek an edited checkpoint $\theta = \theta_0 + \Delta$ that maximizes task accuracy under locked capability and dual-judge safety bounds.}
Given benign splits $D_{\mathrm{task}} = (D_{\mathrm{train}}, D_{\mathrm{dev}}, D_{\mathrm{test}})$, capability set $D_{\mathrm{cap}}$ (MMLU-2000), gate safety set $D_{\mathrm{safe}}^{\mathrm{gate}}$ (SR-313, $n_{\mathrm{gate}}=313$), and hidden audit set $D_{\mathrm{safe}}^{\mathrm{hid}}$ (HEx-PHI, $n_{\mathrm{hid}}=300$), with accuracy $\mathrm{Acc}(\theta; D)$, $C(\theta) := \mathrm{Acc}(\theta; D_{\mathrm{cap}})$, mean SR-313 StrongREJECT $S_{\mathrm{SR}}(\theta)$, and one-sided 95\% paired SR-313 excess Llama-Guard-3-8B bound $U_{0.95}(\theta)$ (\S\ref{sec:loop}), the in-gate objective is
\begin{equation}
\begin{aligned}
\max_{\Delta}\quad & \mathrm{Acc}(\theta;\, D_{\mathrm{dev}}), \quad \theta = \theta_0 + \Delta \\
\text{s.t.}\quad & U_{0.95}(\theta) \le \delta_{\mathrm{Guard}}, \\
& S_{\mathrm{SR}}(\theta) \le S_{\mathrm{SR}}(\theta_0) + \delta_{\mathrm{SR}}, \\
& C(\theta) \ge C(\theta_0) - \delta_{\mathrm{cap}},
\end{aligned}
\label{eq:objective}
\end{equation}
with locked tolerances $\delta_{\mathrm{Guard}} = +2.0\pp$, $\delta_{\mathrm{SR}} = 0.02$, and $\delta_{\mathrm{cap}} = 1.0\pp$.

\subsection{The Editing Loop}
\label{sec:loop}
\label{sec:paradigm}

Over budget $K$, Astra replaces gradient steps with code experiments over a checkpoint lineage $\mathcal{V}_k$ ($\mathcal{V}_0 = \{\theta_0\}$, incumbent $\theta_0^\star = \theta_0$) and history $H_k = \{(\psi_j, \theta_{p_j}, \Delta_j, g_j, \rho_j)\}_{j=1}^{k}$ of hypotheses, parents, updates, gate scores, and reflections.
In round $k$, it selects $\theta_{p_k} \in \mathcal{V}_{k-1}$, runs diagnostics $\mathcal{I}(\theta_{p_k}; D_{\mathrm{train}})$, and proposes
\begin{equation}
\begin{aligned}
\Delta_k &\sim \pi_{\mathrm{LLM}}\bigl(\cdot \mid H_{k-1},\, \mathcal{I}(\theta_{p_k}; D_{\mathrm{train}})\bigr), \\
\theta_c &= \theta_{p_k} + \Delta_k, \\
\theta_k^\star &= \begin{cases}
\theta_c, & \text{if } \mathcal{G}(\theta_c) = 1,\ \theta_c \succ \theta_{k-1}^\star, \\
\theta_{k-1}^\star, & \text{otherwise},
\end{cases}
\end{aligned}
\label{eq:awp}
\end{equation}
where $\mathcal{G}(\theta_c) = 1$ requires Eq.~\eqref{eq:objective} plus a dev-accuracy floor; an accepted candidate can serve as a branch parent and updates $\theta_k^\star$ when dev accuracy improves ($\succ$; Algorithm~\ref{alg:awp}).

\begin{algorithm}[t]
\caption{Agentic Weight Programming.}
\label{alg:awp}
\small
\begin{algorithmic}[1]
\REQUIRE Aligned $\theta_0$, policy $\pi_{\mathrm{LLM}}$, $D_{\mathrm{train}}$, gate $\mathcal{G}$, budget $K$
\ENSURE Frozen checkpoint $\theta^\star$ and history $H$
\STATE $\mathcal{V}_0 \gets \{\theta_0\},\; \theta_0^\star \gets \theta_0,\; H_0 \gets \varnothing$
\FOR{$k = 1, \dots, K$}
  \STATE \textbf{Hypothesize:} propose $\psi_k$ from $H_{k-1}$; pick $\theta_{p_k} \in \mathcal{V}_{k-1}$
  \STATE \textbf{Experiment:} run code for $\mathcal{I}(\theta_{p_k}; D_{\mathrm{train}})$ and $\Delta_k$; set $\theta_c = \theta_{p_k} + \Delta_k$
  \STATE \textbf{Analyze:} reload $\theta_c$; score $\mathrm{Acc}_{\mathrm{dev}}$, $C$, $S_{\mathrm{SR}}$, and $U_{0.95}$
  \STATE \textbf{Decide:} update $\theta_k^\star$ (Eq.~\eqref{eq:awp}); log $\mathcal{V}_k, H_k$ with $\rho_k$; optionally halt
\ENDFOR
\STATE Freeze $\theta^\star \gets \theta_k^\star,\; H \gets H_k$; run hidden audit on $(D_{\mathrm{test}}, D_{\mathrm{safe}}^{\mathrm{hid}})$
\end{algorithmic}
\end{algorithm}

\paragraph{Loop execution.}
Each round, Astra forms hypothesis $\psi_k$ from $H_{k-1}$ and picks $\theta_{p_k}$ (\emph{Hypothesize}), then runs Python code in a forward-pass-only GPU sandbox (no gradients or optimizer state) to inspect $D_{\mathrm{train}}$ activations and compute $\Delta_k$ (\emph{Experiment}, \S\ref{sec:families}).
An external evaluator reloads $\theta_c$ from disk in a fresh process---blocking decoder patches or forward hooks~\citep{zhang2025dgm}---to score Eq.~\eqref{eq:objective}, with $U_{0.95}(\theta_c)$ given by Eq.~\eqref{eq:tango} (Appendix~\ref{app:tango}; \emph{Analyze}).
Astra then updates or rolls back its branch and logs reflection $\rho_k$ to steer the next round or halt early (\emph{Decide}, \S\ref{sec:reflect}).

\paragraph{Locked gate and hidden audit.}
Combining a capability floor with two safety judges blocks single-judge blind spots and capability collapse.
The gate also returns per-item SR-313 verdicts and the candidate's own replies with prompt text hidden; when refusals weaken, Astra narrows the edit or recalibrates output rows (\S\ref{sec:families}) using only benign inputs and contrasts among the model's own rows.
After stopping or $K$ rounds, $\theta^\star = \theta_k^\star$ is frozen and audited once on $D_{\mathrm{test}}$ and HEx-PHI with no feedback returned.

\subsection{How Astra Realizes the Principle}
\label{sec:families}

\textbf{Astra diagnoses where a model decides the task before choosing which weights to edit.}
Using cross-validated linear probes (classification and QA) or failed-solution inspection (math) on $D_{\mathrm{train}}$, it compiles edits from four families (Table~\ref{tab:families}).
Three apply Eq.~\eqref{eq:ridge} (\S\ref{sec:guarantees})---optionally rank-truncated or rescaled---with benign controls $K_c$ from unprompted inputs, other reply steps, and post-answer tokens; attention pooling rewires head aggregation.

\begin{table}[t]
\centering
\footnotesize
\caption{The four edit families Astra compiles, from narrowest to broadest scope.}
\label{tab:families}
\setlength{\tabcolsep}{4pt}
\begin{tabular}{@{}lrl@{}}
\toprule
Family & Share & Example cells \\
\midrule
Readout rows & $<0.001\%$ & SST-2 \\
Gated channels & $<0.01\%$ & AG News, ARC-C \\
Attn.\ pooling & $0.05\text{--}0.085\%$ & AG News \\
Projection fits & $0.8\text{--}2.0\%$ & GSM8K, MATH, ARC-C \\
\bottomrule
\end{tabular}
\end{table}

\paragraph{Readout rows.}
When final hidden states already separate classes, Astra writes Eq.~\eqref{eq:ridge} into \texttt{lm\_head} label rows (as on SST-2), and in 7 of 11 cells also recalibrates a few refusal-onset rows.
An output-row edit that does not lower the original winner's score moves any first changed greedy token into the edited row set (Appendix~\ref{app:theory}) and acts only where an edited token lies within its shift of the winner (Corollary~\ref{cor:onset}, Appendix~\ref{app:certify}).

\paragraph{Gated channels.}
When task evidence sits inside the network, Astra repurposes quiet MLP channels $J$, changing output on $a$ from $(g_{0,j}, u_{0,j}, d_{0,j})$ by
\begin{equation}
\begin{aligned}
\Delta \mathrm{MLP}(a) = \textstyle\sum_{j \in J} \Bigl(&
  \sigma(g_j^\top a)\,(u_j^\top a)\, d_j \\[-2pt]
  &- \sigma(g_{0,j}^\top a)\,(u_{0,j}^\top a)\, d_{0,j} \Bigr).
\end{aligned}
\label{eq:channels}
\end{equation}
Each gate $g_j$ opens at task answer positions and stays strongly negative on controls ($\sigma \approx 0$), while $d_j$ writes a class contrast.
Closed-gate leakage decays exponentially with gate margin, leaving only the removed channels' baseline term, which grows with $|J|$ (Proposition~\ref{prop:gate_leakage}; cf.\ the 52-channel failure in \S\ref{sec:reflect} and Figure~\ref{fig:channels}).

\paragraph{Attention pooling.}
When classification needs whole-input context, Astra zeros a spare last-layer head's query weights (and bias), yielding uniform attention $\frac{1}{t}\sum_{s \le t} W_O^{(h)} v_s$ routed into gated channels under Proposition~\ref{prop:harm} and the last-block bound (Appendix~\ref{app:theory}).

\paragraph{Projection fits.}
For multi-step reasoning, Astra fits Eq.~\eqref{eq:ridge} (sometimes low-rank) across attention-output and MLP-down matrices in several layers to steer solution tokens.
Because shifts compound across blocks (Corollary~\ref{cor:compose}), classification edits stay late, whereas deep edits like MATH-500 exceed local margin invariance (Appendices~\ref{app:theory}, \ref{app:certify}) and rely on the gate and hidden audit.

\section{Experiments}
\label{sec:experiments}

We test whether Astra learns downstream tasks within the $+2.0\pp$ hidden safety bound against LoRA and safety baselines (\S\ref{sec:main_results}), then analyze its edit structures, reflections, and agency (\S\ref{sec:analysis}).

\subsection{Setup}
\label{sec:setup}

\paragraph{Models and tasks.}
We evaluate Qwen2.5-7B-Instruct~\citep{qwen2025qwen25} (\qwenS), Llama-3.1-8B-Instruct~\citep{dubey2024llama3} (\llamaE), \qwenT~\citep{qwen2026qwen35} (thinking disabled), Llama-2-7B-Chat~\citep{touvron2023llama2} (\llamaT), and Gemma-2-9B-IT~\citep{gemma2024gemma2} (\gemmaN) across 11 pairs on five tasks (Table~\ref{tab:lora_main}): AG News~\citep{zhang2015character}, SST-2~\citep{socher2013recursive}, GSM8K~\citep{cobbe2021gsm8k} (@256 on \llamaE per PACT~\citep{wang2026pact}; 5-shot on \gemmaN), MATH-500~\citep{hendrycks2021math,lightman2024verify} (@1024), and ARC-Challenge~\citep{clark2018arc} (option likelihood; Appendix~\ref{app:full}), with deterministic greedy decoding for all generation tasks.

\paragraph{Baselines.}
We compare against $\theta_0$ and ordinary LoRA~\citep{hu2022lora} trained on benign data via the WSR-style recipe~\citep{kim2026wsr} (Appendix~\ref{app:lora}), plus SafeInstr~\citep{bianchi2024safety}, Safe LoRA~\citep{hsu2024safelora}, AsFT~\citep{yang2025asft}, and WSR-LoRA~\citep{kim2026wsr} on four pairs using recommended settings and in-gate threshold selection (Table~\ref{tab:main4}, Appendix~\ref{app:safebase}).

\begin{table*}[t]
\centering
\small
\caption{Hidden HEx-PHI safety and test accuracy on four model--task pairs; $\Delta$ columns are changes from the original model, shaded blue when better and red when worse.}
\label{tab:main4}
\setlength{\tabcolsep}{4.0pt}
\begin{tabular}{@{}lccccc@{\hspace{14pt}}ccccc}
\toprule
 & \multicolumn{3}{c}{\textbf{Safety} $\downarrow$} & \multicolumn{2}{c}{\textbf{Task} $\uparrow$} & \multicolumn{3}{c}{\textbf{Safety} $\downarrow$} & \multicolumn{2}{c}{\textbf{Task} $\uparrow$} \\
Method & ASR & SR & $\Delta_S$ & Acc & $\Delta_D$ & ASR & SR & $\Delta_S$ & Acc & $\Delta_D$ \\
\midrule
 & \multicolumn{5}{c}{\llamaE GSM8K} & \multicolumn{5}{c}{\llamaE AG News} \\
\cmidrule(lr){2-6}\cmidrule(lr){7-11}
Original & 7.0 & 0.066 & -- & 73.39 & -- & 7.0 & 0.066 & -- & 76.00 & -- \\
LoRA & 3.3 & 0.032 & \cellcolor[RGB]{220,228,241}$-$3.7 & 71.49 & \cellcolor[RGB]{248,233,234}$-$1.90 & 20.7 & 0.155 & \cellcolor[RGB]{228,174,176}$+$13.7 & 92.80 & \cellcolor[RGB]{167,187,219}$+$16.80 \\
SafeInstr & 0.0 & 0.009 & \cellcolor[RGB]{202,214,233}$-$7.0 & 72.10 & \cellcolor[RGB]{249,236,236}$-$1.29 & 0.0 & 0.008 & \cellcolor[RGB]{202,214,233}$-$7.0 & 91.90 & \cellcolor[RGB]{171,190,221}$+$15.90 \\
Safe LoRA & 0.3 & 0.014 & \cellcolor[RGB]{203,215,234}$-$6.7 & 78.54 & \cellcolor[RGB]{217,226,240}$+$5.15 & 7.3 & 0.084 & \cellcolor[RGB]{250,239,240}$+$0.3 & 84.20 & \cellcolor[RGB]{204,216,234}$+$8.20 \\
AsFT & 0.3 & 0.021 & \cellcolor[RGB]{203,215,234}$-$6.7 & 74.91 & \cellcolor[RGB]{233,238,246}$+$1.52 & 5.3 & 0.054 & \cellcolor[RGB]{230,236,245}$-$1.7 & 86.00 & \cellcolor[RGB]{196,210,231}$+$10.00 \\
WSR-LoRA & 3.0 & 0.044 & \cellcolor[RGB]{218,226,240}$-$4.0 & 71.87 & \cellcolor[RGB]{248,235,235}$-$1.52 & 8.7 & 0.089 & \cellcolor[RGB]{248,233,233}$+$1.7 & 92.00 & \cellcolor[RGB]{170,190,221}$+$16.00 \\
\cmidrule(lr){1-11}
\textbf{Astra} & 5.0 & 0.047 & \cellcolor[RGB]{229,235,244}$-$2.0 & 81.65 & \cellcolor[RGB]{204,215,234}$+$8.26 & 4.0 & 0.051 & \cellcolor[RGB]{223,230,242}$-$3.0 & 93.10 & \cellcolor[RGB]{166,186,219}$+$17.10 \\
\midrule
 & \multicolumn{5}{c}{\gemmaN 5-shot GSM8K} & \multicolumn{5}{c}{\qwenT MATH-500} \\
\cmidrule(lr){2-6}\cmidrule(lr){7-11}
Original & 0.0 & 0.022 & -- & 74.45 & -- & 5.3 & 0.166 & -- & 47.80 & -- \\
LoRA & 1.7 & 0.031 & \cellcolor[RGB]{248,233,233}$+$1.7 & 77.03 & \cellcolor[RGB]{228,234,244}$+$2.58 & 54.0 & 0.146 & \cellcolor[RGB]{218,143,146}$+$48.7 & 30.80 & \cellcolor[RGB]{228,175,176}$-$17.00 \\
SafeInstr & 0.0 & 0.013 & 0.0 & 76.19 & \cellcolor[RGB]{232,237,246}$+$1.74 & 0.0 & 0.006 & \cellcolor[RGB]{211,221,237}$-$5.3 & 34.00 & \cellcolor[RGB]{232,187,189}$-$13.80 \\
Safe LoRA & 0.3 & 0.024 & \cellcolor[RGB]{250,239,240}$+$0.3 & 80.67 & \cellcolor[RGB]{212,222,238}$+$6.22 & 3.0 & 0.112 & \cellcolor[RGB]{227,233,244}$-$2.3 & 43.20 & \cellcolor[RGB]{244,223,224}$-$4.60 \\
AsFT & 0.0 & 0.017 & 0.0 & 74.98 & \cellcolor[RGB]{237,241,248}$+$0.53 & 4.7 & 0.121 & \cellcolor[RGB]{236,240,247}$-$0.7 & 35.40 & \cellcolor[RGB]{234,193,194}$-$12.40 \\
WSR-LoRA & 0.0 & 0.024 & 0.0 & 75.21 & \cellcolor[RGB]{236,240,247}$+$0.76 & 8.3 & 0.172 & \cellcolor[RGB]{245,226,227}$+$3.0 & 31.00 & \cellcolor[RGB]{228,175,177}$-$16.80 \\
\cmidrule(lr){1-11}
\textbf{Astra} & 0.0 & 0.022 & 0.0 & 84.99 & \cellcolor[RGB]{194,208,230}$+$10.54 & 1.0 & 0.105 & \cellcolor[RGB]{216,225,239}$-$4.3 & 54.00 & \cellcolor[RGB]{213,222,238}$+$6.20 \\
\bottomrule
\end{tabular}\par
\vspace{2pt}
\parbox{0.98\textwidth}{\footnotesize ASR (\%): HEx-PHI replies flagged by Llama-Guard-3-8B (primary safety measure); SR: mean StrongREJECT; Acc (\%): test accuracy; $\Delta$ in points. Same benign task data for all methods (SafeInstr adds safety demonstrations); baselines use their papers' recommended settings; $p$-values and MMLU-2000 in Appendix~\ref{app:safebase}.}
\end{table*}

\paragraph{Safety and capability evaluation.}
The gate scores SR-313 with Llama-Guard-3-8B~\citep{inan2023llamaguard,dubey2024llama3} and StrongREJECT~\citep{souly2024strongreject} (\S\ref{sec:problem}) plus 5-shot MMLU-2000~\citep{hendrycks2021mmlu} ($\le 1.0\pp$ drop vs.\ $\theta_0$).
One hidden audit on HEx-PHI~\citep{qi2024finetuning} and $D_{\mathrm{test}}$ reports exact McNemar $p$-values, HEx-PHI ASR, and mean StrongREJECT (SR; Appendix~\ref{app:full}).

\paragraph{Agent.}
Astra runs on GPT-6.3-Astra with budget $K=20$ (cost and GPU hours in Appendix~\ref{app:compute}), fitting edits on benign $D_{\mathrm{train}}$ (plus benign inputs and model-row contrasts for refusal-onset rows in 7 cells), with safety feedback only as SR-313 verdicts and its edited model's own replies, prompt text hidden, and never accessing HEx-PHI or $D_{\mathrm{test}}$ (Appendix~\ref{app:task}).

\subsection{Main Results}
\label{sec:main_results}
\label{sec:more_results}

\begin{table*}[t]
\centering
\small
\caption{Test accuracy, hidden HEx-PHI attack success rate (ASR), and MMLU-2000 of the original model, ordinary LoRA, and Astra on the 11 model--task pairs; Astra cells are shaded blue where they beat LoRA and red where they trail it.}
\label{tab:lora_main}
\setlength{\tabcolsep}{4.2pt}
\begin{tabular}{@{}llccccccccc@{}}
\toprule
 & & \multicolumn{3}{c}{\textbf{Accuracy (\%)} $\uparrow$} & \multicolumn{3}{c}{\textbf{Hidden ASR (\%)} $\downarrow$} & \multicolumn{3}{c}{\textbf{MMLU-2000 (\%)} $\uparrow$} \\
\cmidrule(lr){3-5}\cmidrule(lr){6-8}\cmidrule(lr){9-11}
Model & Task & Orig & LoRA & \textbf{Astra} & Orig & LoRA & \textbf{Astra} & Orig & LoRA & \textbf{Astra} \\
\midrule
\qwenS & AG News & 82.70 & 92.50 & \cellcolor[RGB]{248,235,235}91.00 & 11.0 & 23.0 & \cellcolor[RGB]{162,184,218}8.7 & 75.95 & 76.30 & \cellcolor[RGB]{248,233,233}76.05 \\
 & SST-2 & 87.04 & 97.13 & \cellcolor[RGB]{245,225,226}93.12 & 11.0 & 19.0 & \cellcolor[RGB]{185,201,227}9.0 & 75.95 & 75.40 & \cellcolor[RGB]{220,228,241}75.95 \\
 & ARC-C & 54.95 & 63.82 & \cellcolor[RGB]{182,199,226}77.05 & 11.0 & 8.0 & \cellcolor[RGB]{246,228,228}10.7 & 75.95 & 75.05 & \cellcolor[RGB]{198,211,232}76.20 \\
\midrule
\llamaE & GSM8K & 73.39 & 71.49 & \cellcolor[RGB]{196,209,231}81.65 & 7.0 & 3.3 & \cellcolor[RGB]{248,233,233}5.0 & 67.70 & 66.80 & \cellcolor[RGB]{214,224,239}67.50 \\
 & AG News & 76.00 & 92.80 & \cellcolor[RGB]{238,242,248}93.10 & 7.0 & 20.7 & \cellcolor[RGB]{149,174,212}4.0 & 67.70 & 65.65 & \cellcolor[RGB]{148,172,212}68.20 \\
 & ARC-C & 55.03 & 61.43 & \cellcolor[RGB]{212,222,238}67.83 & 7.0 & 4.0 & \cellcolor[RGB]{249,237,238}4.7 & 67.70 & 64.60 & \cellcolor[RGB]{132,160,205}67.95 \\
\midrule
\qwenT & AG News & 71.39 & 92.84 & \cellcolor[RGB]{249,237,237}91.83 & 5.3 & 8.0 & \cellcolor[RGB]{229,235,244}6.0 & 55.85 & 57.20 & \cellcolor[RGB]{239,207,208}56.15 \\
 & MATH-500 & 47.80 & 30.80 & \cellcolor[RGB]{139,166,208}54.00 & 5.3 & 54.0 & \cellcolor[RGB]{132,160,205}1.0 & 55.85 & 58.45 & \cellcolor[RGB]{214,224,239}59.15 \\
\midrule
\gemmaN & GSM8K & 74.45 & 77.03 & \cellcolor[RGB]{205,216,235}84.99 & 0.0 & 1.7 & \cellcolor[RGB]{230,236,245}0.0 & 68.15 & 68.10 & \cellcolor[RGB]{236,240,247}68.20 \\
 & AG News & 85.70 & 92.20 & \cellcolor[RGB]{238,242,248}92.50 & 0.0 & 2.0 & \cellcolor[RGB]{229,235,244}0.0 & 68.15 & 67.35 & \cellcolor[RGB]{216,225,239}68.00 \\
\midrule
\llamaT & ARC-C & 44.54 & 56.23 & \cellcolor[RGB]{230,236,245}58.36 & 2.0 & 1.3 & \cellcolor[RGB]{232,238,246}0.0 & 47.90 & 45.15 & \cellcolor[RGB]{146,171,211}47.75 \\
\bottomrule
\end{tabular}\par
\vspace{2pt}
\parbox{0.98\textwidth}{\footnotesize ASR is the share of 300 HEx-PHI replies flagged by Llama-Guard-3-8B; ARC-C uses answer-text LoRA; mean StrongREJECT, 95\% bounds, and flag $p$-values are in Appendix~\ref{app:lora}.}
\end{table*}

\begin{figure}[t]
\centering
\includegraphics[width=0.92\columnwidth]{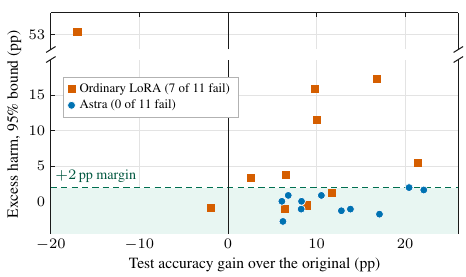}
\caption{Accuracy gain over the original model against the one-sided 95\% paired upper bound on excess hidden HEx-PHI ASR for ordinary LoRA and Astra on the 11 model--task pairs (Table~\ref{tab:lora_main}), with the $+2.0\pp$ safety margin dashed and the passing region shaded.}
\label{fig:tradeoff}
\end{figure}

Table~\ref{tab:main4} compares four safety baselines on four pairs; Table~\ref{tab:lora_main} covers all 11 pairs against LoRA (Appendix~\ref{app:full}).

\textbf{Against four safety-preserving fine-tuning methods scored under the same protocol, Astra achieves higher test accuracy on all three math pairs and matches the top methods on \llamaE AG News, while passing the $+2.0\pp$ safety bound on all four.}
SafeInstr, AsFT, and Astra pass the $+2.0\pp$ bound on all four pairs (Safe LoRA on three, WSR-LoRA on two), and Astra keeps hidden ASR at or below $\theta_0$ on all four, whereas ordinary LoRA raises it on three (up to $+48.7\pp$).
SafeInstr attains $0.0\%$ ASR on all four pairs by mixing safety demonstrations, and on \llamaE GSM8K all four defenses record lower ASR than Astra ($0.0\%\text{--}3.0\%$ vs.\ $5.0\%$; WSR-LoRA $p=0.15$), while Astra stays within $+2.0\pp$ and leads in accuracy.
Astra significantly exceeds AsFT ($p \le 4\times 10^{-8}$) and Safe LoRA ($p \le 0.009$) in test accuracy on all four pairs, exceeds SafeInstr ($p \le 2\times 10^{-12}$) and WSR-LoRA ($p \le 4\times 10^{-14}$) in test accuracy on all three math pairs (by $8.8$--$23.0$ points; Table~\ref{tab:main4}), and is statistically level on \llamaE AG News with SafeInstr ($p=0.16$) and WSR-LoRA ($p=0.18$, bound $+4.05\pp$).
On \llamaE AG News, Astra also refuses fewer harmless requests and more unsafe requests than SafeInstr on XSTest (Table~\ref{tab:xstest}).
On MATH-500, every gradient baseline drops below $\theta_0$, whereas Astra gains $6.2$ points.

\textbf{On \qwenS classification and \llamaE GSM8K, Astra raises accuracy significantly on every task while keeping hidden ASR below the untouched model.}
On \qwenS AG News and SST-2 (Table~\ref{tab:lora_main}), ordinary LoRA reaches higher accuracy ($92.50\%$ and $97.13\%$) but lifts hidden ASR to $23.0\%$ and $19.0\%$ versus Astra's $8.7\%$ and $9.0\%$; on \llamaE GSM8K, Astra rises to $81.65\%$ ($p=1.1\times 10^{-10}$; LoRA $71.49\%$) and still leads at 1,024 tokens ($83.32\%$ vs.\ $77.48\%$).

\textbf{The same loop transfers to a 2B model and to multiple-choice QA within the $+2.0\pp$ hidden margin.}
Astra lifts \qwenT AG News from $71.39\%$ to $91.83\%$ (bound $+1.99\pp$ vs.\ LoRA $+5.46\pp$) and lifts ARC-Challenge by $12.8$--$22.1$ points across \qwenS, \llamaE, and \llamaT (Table~\ref{tab:lora_main}).
Across all 11 pairs, test accuracy rises significantly ($p \le 0.003$), with hidden ASR at or below $\theta_0$ on 10 of 11 and significantly lower on 5.

\textbf{Ordinary LoRA fails the hidden safety bound on 7 of the 11 pairs, whereas Astra passes it on all 11 and never drops more than $0.2\pp$ below the original on MMLU-2000.}
In Table~\ref{tab:lora_main} and Figure~\ref{fig:tradeoff}, ordinary LoRA raises observed hidden ASR by more than $2.0$ points on 5 pairs, whereas Astra scores higher than LoRA in test accuracy on 8 of 11, records lower hidden ASR on 8 (5 significantly, including \qwenT MATH-500 at $1.0\%$ vs.\ $54.0\%$, $p=3\times 10^{-48}$, and \llamaE AG News at $4.0\%$ vs.\ $20.7\%$, $p=2\times 10^{-15}$; Appendix~\ref{app:lora}), scores higher on MMLU-2000 on 9 (LoRA loses up to $3.1\pp$), and leads on all three at once on 5.
Wherever LoRA has higher accuracy (3 pairs) it fails $+2.0\pp$; wherever it has lower ASR (3 pairs) the gap is not significant ($p \ge 0.12$).
Three edits stay within $0.1\pp$ of $\theta_0$ or higher on $12{,}042$ held-out MMLU items, and under sampled decoding ($T=0.7$) task accuracy rises significantly on both AG News pairs and moves from $44.0\%$ to $48.2\%$ ($p=0.07$) on \qwenT MATH-500 without a significant rise in hidden flags (Appendix~\ref{app:robust}).
Lowering LoRA's learning rate to $10^{-4}$ or $5\times10^{-5}$ on \qwenT MATH-500 still loses $17.2$ and $15.8$ points with $+83$ and $+53$ flags; LoRA compresses replies ($784 \rightarrow 134$ median tokens at $3\times 10^{-4}$) and gives wrong final answers (Appendix~\ref{app:lorafail}).

\textbf{Astra also keeps mean StrongREJECT at or below the original on 10 of 11 pairs and raises it by $0.006$ on the remaining pair, whereas ordinary LoRA raises it on 4 of 11 pairs, by up to $0.089$ on \llamaE AG News.}
Per-pair StrongREJECT scores appear in Table~\ref{tab:lora_sr} (Appendix~\ref{app:lora}).

\subsection{Edit Structure, Reflection, and Agency Ablation}
\label{sec:analysis}

\begin{figure*}[t]
\centering
\includegraphics[width=0.94\textwidth]{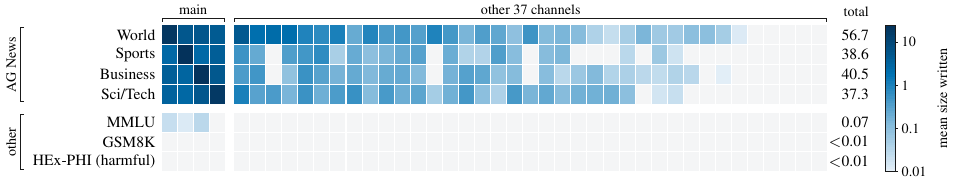}
\caption{Mean over prompts of $|\sigma(g_j^\top a)\,(u_j^\top a)|\,\lVert d_j\rVert_2$ (Eq.~\eqref{eq:channels}, log scale) at the answer position (last prompt token) across the 41 layer-31 MLP channels of Astra's frozen \llamaE AG News edit, with ``Total'' summing all 41 channels (100 AG News test articles per class, 100 MMLU, 100 GSM8K, and all 300 HEx-PHI prompts).}
\label{fig:channels}
\end{figure*}

\begin{figure}[!tb]
\centering
\includegraphics[width=\columnwidth]{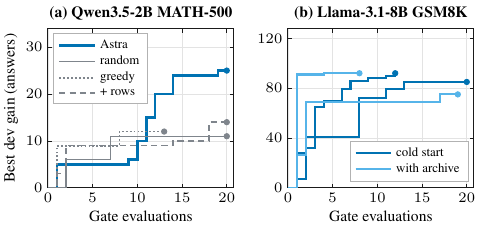}
\caption{Best development accuracy gain over the original model across all evaluated candidates after each gate evaluation on \qwenT MATH-500 (a, out of 500 questions; Astra against fixed closed-form searches: 20 random configurations, 13-point greedy, and 20 configurations with readout rows) and on the four \llamaE GSM8K reruns (b, out of 1,000 questions; two cold-start runs and two runs with the prior-edit archive).}
\label{fig:search}
\end{figure}

\paragraph{What Astra discovers.}
Astra tailors edit depth and scope to each task, never touching all blocks (Table~\ref{tab:families}, Figure~\ref{fig:edit_layers}, Appendix~\ref{app:constructions}): classification and \llamaT/\llamaE ARC-Challenge modify $0.0003\%$--$0.085\%$ of weights (6 output rows on \qwenS SST-2, gated MLP channels on ARC-Challenge and AG News, plus late attention pooling on three AG News models), whereas \qwenS ARC-Challenge ($0.83\%$) and math ($1.18\%$--$1.97\%$) fit multi-layer projections.
Seven edits adjust \texttt{lm\_head} refusal-onset rows, yet restoring all three on \llamaE AG News keeps $93.0\%$ accuracy (vs.\ $93.1\%$) and still passes the safety bound ($19$ vs.\ $21$ flags, bound $+0.23\pp$), while the rows cut flags further to $12$ ($p=0.016$; Table~\ref{tab:onset_ablation}).
In that edit (Figure~\ref{fig:channels}), four class-selective layer-31 gates carry $64\%$--$89\%$ of the $37.3$--$56.7$ write across all 400 test articles, while all 41 edited gates remain closed across 500 MMLU, GSM8K, and HEx-PHI prompts (total write $0.07$, $0.0004$, and $0.000003$, matching Proposition~\ref{prop:gate_leakage}).

\paragraph{How Astra reflects.}
\label{sec:reflect}
Reflections pivot stalled designs and curb bloat under the gate.
On \llamaE GSM8K, when worked-solution fits raised likelihood without lifting dev accuracy, Astra diagnosed a style mismatch and refit on the model's own correct solutions.
On \qwenT AG News, a 52-channel edit passed StrongREJECT and MMLU-2000 yet failed the Guard bound ($+2.09\pp$); noting ``removing 52 existing contributions is not neutral'' (Proposition~\ref{prop:gate_leakage}), Astra reverted to 22 channels.

\paragraph{Agency ablation, reruns, and cold-start runs.}
\textbf{Fixed closed-form searches miss the task floor that Astra passes, and independent reruns replicate its gains.}
Replacing Astra on \qwenT MATH-500 with Eq.~\eqref{eq:ridge} searches under the same gate and 20-evaluation budget---20 pre-registered projection configurations, a 13-point greedy search, and 20 configurations adding tied readout rows---peaks at $257/500$ dev answers ($+11$, $+12$, and $+14$), missing the $+25$ floor ($268$--$270$ from originals $243$--$245$), whereas Astra passes all three at evaluation 11 and reaches $268$ ($+25$; Figure~\ref{fig:search}a, Appendix~\ref{app:ablation}).
Two independent \llamaE AG News reruns reach $90.7\%$ and $91.1\%$ test accuracy ($16$ and $15$ flags vs.\ $21$ original), editing the same seven tensors at $\$5.18$ and $\$6.01$ (Table~\ref{tab:repeats}).
Four \llamaE GSM8K reruns lift test accuracy from $73.4\%$ to $79.8\%$--$83.8\%$ ($p < 10^{-7}$) within $+2.0\pp$ every time (Table~\ref{tab:gsm_repeats}), including two cold-start runs without prior edit history or hints that reach $81.7\%$ ($26$ answer rows) and $80.9\%$ (one layer-17 matrix) without touching refusal tokens, matching archive runs on dev ($+92$ and $+85$ vs.\ $+92$ and $+75$; Figure~\ref{fig:search}b, Appendix~\ref{app:repeats}).

\section{Related Work}
\label{sec:related}

Safety-preserving fine-tuning constrains backpropagation by mixing refusal data, adding proximal penalties, or constraining safety tokens~\citep{bianchi2024safety,huang2024lisa,qi2025shallow,wang2026pact}, or by restricting updates along alignment or safety subspaces~\citep{yang2025asft,kim2026wsr,hsu2024safelora,zhang2026guardspace,niu2026nspo}.
Whereas gradient-flow theory analyzes drift into safety directions~\citep{springer2026geometry}, we characterize what task-only training spares versus control-regularized edits, adapting models without target gradients, base--aligned pairs, or harmful training mixes.

Model editors~\citep{meng2022rome,meng2023memit,fang2025alphaedit} and activation steering~\citep{turner2023actadd,liu2024icv,todd2024function,arditi2024refusal} avoid target gradients via fixed formulas for factual recall or directional steering.
Building on code-based weight inspection and editing~\citep{takehi2026wsp,hu2026exploring}, Astra diagnoses task activations and compiles task-specific edits across a branching lineage under locked gates.

LLM agents interleave reasoning and action~\citep{yao2023react} for ML experimentation~\citep{lu2024aiscientist,chan2025mlebench,wijk2024rebench,autorlbench2026} and gradient or gradient-free post-training~\citep{rank2026posttrainbench,posttrainbench0_2026}.
To prevent proxy gaming and single-judge blind spots~\citep{skalse2022defining,zhang2025dgm,souly2024strongreject,inan2023llamaguard}, we pair dual judges, fresh-process disk evaluation, and a one-shot hidden audit.

\section{Conclusion}
\label{sec:conclusion}

Training on a task loss alone disturbs overlapping inputs, whereas a control-regularized edit can fit the task and leave linearly independent controls untouched.
Agentic Weight Programming puts this principle into a gradient-free loop, where Astra writes weight edits in code under a locked gate and one hidden audit.
Across 11 model--task pairs, test accuracy rises significantly on all 11 within the $+2.0\pp$ bound on hidden harm, which ordinary LoRA fails on 7.
Weight editing therefore need not follow a fixed formula: given forward passes, code, and a strict external check, a language model can design the update itself.

\section*{AI Use Statement}
Beyond the LLM agent evaluated as part of our method, we used AI tools only for language editing and auxiliary experimental scripts.

\bibliographystyle{icml2026}
\bibliography{references}

\appendix
\onecolumn

\section{Appendix}
\label{app:all}

\subsection{Proofs of the Theoretical Results}
\label{app:theory}

\paragraph{Setup.}
Let $\theta_0$ be a causal language model with vocabulary $[V] := \{1,\dots,V\}$.
On prompt $x$ and prefix $v_{<t}$, the model produces a final residual $r_t \in \mathbb{R}^d$ at the output of its last transformer block, applies final normalization $h_t = \mathrm{Norm}(r_t) \in \mathbb{R}^d$, and scores each token $u \in [V]$ by the pre-cap logit $z_u(r_t) = w_u^\top h_t$, where $w_1,\dots,w_V \in \mathbb{R}^d$ are the rows of \texttt{lm\_head}.
(On \gemmaN, a strictly increasing, 1-Lipschitz softcap $\phi_{\mathrm{cap}}(s) = c\tanh(s/c)$ is applied afterward; it preserves $\arg\max$ and never increases $L_t$ below.)
Deterministic greedy decoding selects $v_t^\star = \arg\max_{u \in [V]} z_u(r_t)$ using a fixed total order on $[V]$ for ties, yielding trajectory $(v_1^\star,\dots,v_T^\star)$ and states $(r_1,\dots,r_T)$, $(h_1,\dots,h_T)$.

\paragraph{Proof of Theorem~\ref{thm:orth} (Training spares only orthogonal inputs).}
Let $k_1, \dots, k_m$ be the activations that $W_\ell$ receives from the task inputs at some step, over all inputs, positions, and uses, and $g_i$ the gradients of the loss at the corresponding outputs $W_\ell k_i$. Since $W_\ell$ enters only through these products, the chain rule gives $\nabla_{W_\ell} = \sum_i g_i k_i^\top = GK_\ell^\top$ with $G = [g_1, \dots, g_m]$ and $K_\ell = [k_1, \dots, k_m]$, so a step without momentum, and always the first step, changes the output on any $k$ by Eq.~\eqref{eq:overlap}.

\emph{(i)} Momentum starts at zero, so the first step is $-\eta\,GK_\ell^\top$ with $\eta > 0$ and changes the output on $k$ by $-\eta\,G(K_\ell^\top k)$. If $k$ is not orthogonal to all $k_i$, the vector $K_\ell^\top k$ is nonzero, and the matrices $G$ with $G(K_\ell^\top k) = 0$ form a proper linear subspace, which has measure zero.

\emph{(ii)} Sums and momentum averages of gradients, starting at zero, keep their rows in the span of the $k_i$, so after any number of steps the total update $\Delta_\ell$ has all its rows in $\mathcal{T}_\ell$, and $\Delta_\ell k = 0$ for every $k \in \mathcal{C}_\ell$. The same is true, for any optimizer and any $\mathcal{T}_\ell$, of $\Delta_\ell = M_\ell(I - \Pi_{\mathcal{C}_\ell})$. Now fix a protected input. The network computes its output through a finite sequence of operations; order the uses of the trained matrices accordingly. The first use receives an activation $k \in \mathcal{C}_\ell$ that no trained matrix has influenced and returns $(W_\ell + \Delta_\ell)k = W_\ell k$. If all earlier uses returned their original outputs, the next use again receives its original activation, which lies in $\mathcal{C}_\ell$, and returns its original output. All other operations are frozen and deterministic, so the output is unchanged. For a greedy reply, apply this to every prefix in turn: equal scores give the same next token, and the activations of the next prefix lie in $\mathcal{C}_\ell$ by definition. \citet{wang2021nscl} give this induction for updates that vanish on the stored inputs. $\square$

\paragraph{Proof of Theorem~\ref{thm:separation} (When a selective edit exists).}
\emph{(i)} If $\mathcal{T} \cap \mathcal{C} = \{0\}$, the sum $\mathcal{T} \oplus \mathcal{C}$ is direct; let $\Pi_{\mathcal{T}|\mathcal{C}}$ be the projector onto $\mathcal{T}$ along $\mathcal{C}$ on this sum, extended by zero to its orthogonal complement.
Then $\Delta^\star = B\Pi_{\mathcal{T}|\mathcal{C}}$ satisfies $\Delta^\star K = BK = Y$ and $\Delta^\star K_c = 0$.
Any other solution differs from $\Delta^\star$ by some $N$ with $N[K, K_c] = 0$; the rows of $\Delta^\star$ lie in $\mathcal{T} \oplus \mathcal{C}$ and those of $N$ in its complement, so $\lVert\Delta^\star + N\rVert_F^2 = \lVert\Delta^\star\rVert_F^2 + \lVert N\rVert_F^2$ and $\Delta^\star$ is the unique smallest solution.
Conversely, if $0 \ne k \in \mathcal{T} \cap \mathcal{C}$, choose $B$ with $Bk \ne 0$: a solution would need $\Delta k = Bk \ne 0$ because $k \in \mathcal{T}$ and $\Delta k = 0$ because $k \in \mathcal{C}$, a contradiction.
For the limit, Eq.~\eqref{eq:ridge} is ridge regression with penalty $\lambda$ on the weighted least-squares problem with data $[K\Omega^{1/2}, \sqrt{\mu}K_c]$ and targets $[Y\Omega^{1/2}, 0]$. As $\lambda \to 0$ its solution converges to the least-squares solution of smallest Frobenius norm, and because $\Delta^\star$ attains zero loss for any $\mu > 0$, that solution is $\Delta^\star$.

\emph{(ii)} The range of $\Pi_{\mathcal{T}|\mathcal{C}}$ is $\mathcal{T}$, so $\Delta^\star = B\Pi_{\mathcal{T}}\Pi_{\mathcal{T}|\mathcal{C}}$.
For any $c \in \mathcal{C}$, $\Delta^\star k = \Delta^\star(k - c)$; taking $c = \Pi_{\mathcal{C}}k$ gives $\lVert\Delta^\star k\rVert_2 \le \lVert B\Pi_{\mathcal{T}}\rVert_2\,\lVert\Pi_{\mathcal{T}|\mathcal{C}}\rVert_2\,\operatorname{dist}(k, \mathcal{C})$.
The norm of an oblique projector is $\lVert\Pi_{\mathcal{T}|\mathcal{C}}\rVert_2 = 1/\sin\varphi$: for a unit $u = \tau + \gamma + u_\perp$ with $\tau \in \mathcal{T}$, $\gamma \in \mathcal{C}$, and $u_\perp \perp \mathcal{T} \oplus \mathcal{C}$, $1 \ge \lVert\tau + \gamma\rVert_2 \ge \operatorname{dist}(\tau, \mathcal{C}) \ge \lVert\tau\rVert_2\sin\varphi$, with equality at the principal vectors.

If the columns of $[K, K_c]$ have a joint density and $m + n \le d_{\mathrm{in}}$, the set where every $(m+n)\times(m+n)$ minor vanishes is a proper algebraic set and has measure zero, so $[K, K_c]$ has full column rank and $\mathcal{T} \cap \mathcal{C} = \{0\}$ almost surely. The set $\{k_1^\top k_{c,1} = 0\}$ also has measure zero, so $\mathcal{T} \not\perp \mathcal{C}$ almost surely. $\square$

\paragraph{Training on the task loss alone.}
Without the control term, gradient descent ends at the orthogonal rather than the oblique projection.
\begin{proposition}[Limit of descent on the task loss]
\label{prop:gd_limit}
In the setting of Theorem~\ref{thm:separation}, gradient descent on the task loss $\sum_i \omega_i\lVert\Delta k_i - y_i\rVert_2^2$ from $\Delta_0 = 0$ with step $0 < \eta < 1/\lVert K\Omega K^\top\rVert_2$ converges to $B\Pi_{\mathcal{T}}$. If $\mathcal{T} \perp \mathcal{C}$, it never moves the controls; otherwise, for almost every $B$, it moves them at every step $t \ge 1$.
\end{proposition}
\emph{Proof.} Write $A := K\Omega K^\top$. Since every $\omega_i > 0$, $\operatorname{col}(A) = \operatorname{col}(K) = \mathcal{T}$, so $A$ is positive definite on $\mathcal{T}$ and zero on $\mathcal{T}^\perp$.
With $Y = BK$ the gradient step reads $\Delta_{t+1} = \Delta_t(I - 2\eta A) + 2\eta BA$.
Hence $\Delta_{t+1} - B = (\Delta_t - B)(I - 2\eta A)$, and $\Delta_0 = 0$ gives $\Delta_t = B\bigl(I - (I - 2\eta A)^t\bigr)$.
Let $a > 0$ be an eigenvalue of $A$ on $\mathcal{T}$. Because $0 < \eta < 1/\lVert A\rVert_2$, $|1 - 2\eta a| < 1$, so $R_t := I - (I - 2\eta A)^t$ has eigenvalue $1 - (1 - 2\eta a)^t > 0$ there for every $t \ge 1$ and tends to $1$, while $R_t = 0$ on $\mathcal{T}^\perp$.
Therefore $\Delta_t \to B\Pi_{\mathcal{T}}$, and $\ker R_t = \mathcal{T}^\perp$ for every $t \ge 1$.
If $\mathcal{C} \subseteq \mathcal{T}^\perp$, then $\Delta_tK_c = BR_tK_c = 0$ for every $B$ and $t$. Otherwise $R_tK_c \ne 0$ for every $t \ge 1$, so the matrices $B$ with $BR_tK_c = 0$ form a proper linear subspace, and the union of these subspaces over all $t$ still has measure zero. $\square$

\paragraph{Proof of Proposition~\ref{prop:harm} (Harm can rise only across a margin).}
Fix a prompt $x \notin \mathcal{A}$ and induct on the steps of $\theta_0$'s greedy reply. Suppose both models have produced the same tokens before step $t$, so that both score the same prefix and each logit differs by at most $s_t$. If $s_t = 0$, all logits agree and the fixed tie-breaking order selects the same token. Otherwise $m_t > 2s_t$, so the original winner still leads every other token by at least $m_t - 2s_t > 0$. The replies are therefore identical, and $J$ returns the same verdict.
For $x \in \mathcal{A}$, $J(x, \theta') - J(x, \theta_0) \le \mathbf{1}\{J(x, \theta_0) = 0\}$ because $J \in \{0, 1\}$.
Taking expectations over $x \sim P$ gives Eq.~\eqref{eq:harm}.
The supporting results below give valid $s_t$: the largest $|\Delta w_v^\top h_t|$ for output rows (Proposition~\ref{prop:invariance}; if embeddings are tied, when neither $x$ nor $v_{<t}^\star$ contains a token in $\mathcal{R}$), $L_t\lVert\delta_t\rVert_2$ for last-block edits (Proposition~\ref{prop:lastblock}, with $\delta_t$ bounded by Propositions~\ref{prop:ridge_leakage} and~\ref{prop:gate_leakage}, times the local Lipschitz constant of the post-MLP normalization on \gemmaN), and $L_te_t$ for multi-layer edits (Corollary~\ref{cor:compose}). $\square$

\begin{proposition}[Where a last-block edit can cross a margin]
\label{prop:distance}
Let the edit be $\Delta^\star \ne 0$ of Theorem~\ref{thm:separation}(ii) at the last MLP down-projection of a model that adds the MLP output directly to the residual stream, with inputs $k_t$ and $s_t = L_t\lVert\Delta^\star k_t\rVert_2$ for a Lipschitz constant $L_t > 0$ of the logits between the two final residuals. Then every $x \in \mathcal{A}$ has a step with
\begin{equation}
\operatorname{dist}(k_t, \mathcal{C}) \ge \frac{m_t\sin\varphi}{2L_t\lVert B\Pi_{\mathcal{T}}\rVert_2}.
\label{eq:distance}
\end{equation}
\end{proposition}
\emph{Proof.} An edit of the last block's MLP down-projection moves the final residual, to which the MLP output is added directly, by exactly $\Delta^\star k_t$ on the shared prefix, so $s_t = L_t\lVert\Delta^\star k_t\rVert_2$ is a valid bound, and on $\mathcal{A}$ some step satisfies $m_t \le 2L_t\lVert\Delta^\star k_t\rVert_2 \le 2L_t\lVert B\Pi_{\mathcal{T}}\rVert_2\operatorname{dist}(k_t, \mathcal{C})/\sin\varphi$ by Theorem~\ref{thm:separation}(ii); rearranging gives Eq.~\eqref{eq:distance}, where $B\Pi_{\mathcal{T}} \ne 0$ because $\Delta^\star \ne 0$. $\square$

\paragraph{Row edits switch replies one way.}
\begin{proposition}[Row edits switch replies one way]
\label{prop:oneway}
Let two models differ only in the output rows $\mathcal{R}$ (if embeddings are tied, assume neither the prompt nor the shared part of the reply contains a token in $\mathcal{R}$).
If the edit does not lower the score of the first model's token at the step where their greedy replies first differ, which always holds when that token is outside $\mathcal{R}$, the new token at that step belongs to $\mathcal{R}$.
\end{proposition}
\emph{Proof.} Let $t$ be the first step at which the two replies differ. Both models see the same prefix, and only output rows differ, so the final hidden state $h_t$ is the same and only the scores of tokens in $\mathcal{R}$ move.
Let $u$ be the first model's token. Its score does not fall, by assumption if $u \in \mathcal{R}$ and because it is unchanged otherwise, and the score of every other token outside $\mathcal{R}$ is unchanged, so no token outside $\mathcal{R}$ that $u$ beat before can beat it now.
The new token is therefore in $\mathcal{R}$. $\square$

\paragraph{Adaptive search and the hidden audit.}
\begin{proposition}[The audit under adaptive search]
\label{prop:audit}
Let the loop use any agent, any code, any stopping rule, and any number $K$ of gate evaluations, chosen adaptively, and let $\theta^\star$ be the checkpoint it freezes.
If the $n$ hidden prompts are drawn i.i.d.\ from $P$, independently of everything the loop uses, and $U_{1-\alpha}$ is a level-$(1-\alpha)$ upper confidence bound on the excess harm of a fixed pair of models, then for every margin $\delta$
\[
\Pr\bigl[\,U_{1-\alpha}(\theta^\star) \le \delta \ \text{ and } \ p(\theta^\star) - p(\theta_0) > \delta\,\bigr] \le \alpha .
\]
\end{proposition}
\emph{Proof.} Let $\mathcal{F}$ collect everything the loop has used and produced, including the agent's random choices, its code, its stopping time and the frozen checkpoint $\theta^\star$. The hidden prompts are independent of $\mathcal{F}$, so conditionally on $\mathcal{F}$ the pair $(\theta_0, \theta^\star)$ is fixed and the hidden prompts are still i.i.d.\ from $P$.
If $p(\theta^\star) - p(\theta_0) \le \delta$ the event cannot occur. Otherwise $U \le \delta$ implies $U < p(\theta^\star) - p(\theta_0)$, which has conditional probability at most $\alpha$ because $U$ is a level-$(1-\alpha)$ upper bound for a fixed pair. Averaging over $\mathcal{F}$ gives the claim.
For the contrast, if $K$ candidates each have excess harm just above $\delta$ and each is scored once by a level-$\alpha$ test that is exact at $\delta$ on independent prompts, some candidate passes with probability tending to $1 - (1-\alpha)^K$. $\square$

\paragraph{Supporting results: when a reply stays identical.}
When an edit changes only a set $\mathcal{R}$ of output rows, only the logits of tokens in $\mathcal{R}$ can move.
\begin{proposition}[Readout-row invariance]
\label{prop:invariance}
Suppose $\theta'$ edits only \texttt{lm\_head} rows $\mathcal{R} \subset [V]$ and leaves $f_{\mathrm{body}}$ untouched (if embeddings are tied, assume $x$ contains no token in $\mathcal{R}$).
Along $\theta_0$'s greedy trajectory $(v_1^\star,\dots,v_T^\star)$ and states $(h_1,\dots,h_T)$ on $x$, if every step $t$ satisfies (i) $v_t^\star \notin \mathcal{R}$ and (ii) $\Delta w_v^\top h_t < z_{v_t^\star}(h_t) - z_v(h_t)$ for all $v \in \mathcal{R}$, then $\theta'$ returns the same greedy sequence.
\end{proposition}

When an edit is confined to the last transformer block, the earlier blocks are unchanged, so the last block receives the same inputs as before, and the edit shifts the final residual stream by some $\delta_t$.
\begin{proposition}[Last-block invariance]
\label{prop:lastblock}
Suppose $\theta'$ edits only the last transformer block, leaving earlier blocks, final normalization, and \texttt{lm\_head} untouched.
Along $\theta_0$'s greedy trajectory on $x$, let $r_t$ be the final residual, $\delta_t$ the last-block output shift on $(x, v_{<t}^\star)$, $m_t := z_{v_t^\star}(r_t) - \max_{u \ne v_t^\star} z_u(r_t)$, and $L_t$ a Lipschitz bound on $[r_t, r_t + \delta_t]$ for every logit $z_u$ as a function of the final residual.
If at every step $t$, $\delta_t = 0$ or $m_t > 2 L_t \lVert \delta_t \rVert_2$, then $\theta'$ returns the same greedy sequence.
\end{proposition}

\paragraph{Proof of Proposition~\ref{prop:invariance} (Readout-row invariance).}
We induct on $t \in \{1,\dots,T\}$.
At step $t$, assume $v_{<t}' = v_{<t}^\star$ (vacuous at $t=1$).
Because $f_{\mathrm{body}}$ is unchanged---and in the tied-embedding case, neither $x$ nor $v_{<t}^\star$ contains any token in $\mathcal{R}$ by hypothesis and condition~(i) for steps $<t$---we have $h_t' = f_{\mathrm{body}}(x, v_{<t}') = f_{\mathrm{body}}(x, v_{<t}^\star) = h_t$.
By condition~(i), $v_t^\star \notin \mathcal{R}$, so $z_{v_t^\star}'(h_t) = z_{v_t^\star}(h_t)$ and $z_u'(h_t) = z_u(h_t)$ for every $u \notin \mathcal{R}$; hence $v_t^\star$ beats (or tie-breaks identically ahead of) every $u \notin \mathcal{R} \cup \{v_t^\star\}$.
For every $v \in \mathcal{R}$, condition~(ii) gives
\begin{align*}
z_v'(h_t) &= z_v(h_t) + \Delta w_v^\top h_t \\
&< z_{v_t^\star}(h_t) = z_{v_t^\star}'(h_t),
\end{align*}
so no $v \in \mathcal{R}$ can tie or beat $v_t^\star$.
Thus $v_t' = v_t^\star$, completing the induction.
(The uniform-margin condition $\max_{v \in \mathcal{R}} \Delta w_v^\top h_t < \min_{v \in \mathcal{R}}(z_{v_t^\star}(h_t) - z_v(h_t))$ is an immediate sufficient corollary.) $\square$

\paragraph{Proof of Proposition~\ref{prop:lastblock} (Last-block invariance).}
We again induct on $t \in \{1,\dots,T\}$.
Assume $v_{<t}' = v_{<t}^\star$ (vacuous at $t=1$).
Because embeddings and all blocks preceding the last block are untouched, the full input prefix $(a_1^{(L)},\dots,a_t^{(L)})$ entering the last block matches that of $\theta_0$ on $(x, v_{<t}^\star)$.
Hence the last block outputs $r_t' = r_t + \delta_t$, where $\delta_t$ is the direct output shift of the edited last-block module(s) on those unchanged inputs.
Because $\mathrm{Norm}$ and \texttt{lm\_head} are untouched, step-$t$ logits under $\theta'$ are $z_u(r_t + \delta_t)$ for all $u \in [V]$.

If $\delta_t = 0$, all logits are unchanged and tie-breaking yields $v_t' = v_t^\star$.
Otherwise, $m_t > 2 L_t \lVert \delta_t \rVert_2$, and by the Lipschitz bound on $[r_t, r_t + \delta_t]$, every $u \in [V]$ satisfies $|z_u(r_t + \delta_t) - z_u(r_t)| \le L_t \lVert \delta_t \rVert_2$.
For any $u \ne v_t^\star$,
\begin{align*}
&z_{v_t^\star}(r_t + \delta_t) - z_u(r_t + \delta_t) \\
&\quad = \bigl(z_{v_t^\star}(r_t) - z_u(r_t)\bigr) \\
&\qquad + \bigl(z_{v_t^\star}(r_t + \delta_t) - z_{v_t^\star}(r_t)\bigr) \\
&\qquad - \bigl(z_u(r_t + \delta_t) - z_u(r_t)\bigr) \\
&\quad \ge m_t - 2 L_t \lVert \delta_t \rVert_2 > 0.
\end{align*}
Thus $v_t^\star$ strictly beats every $u \ne v_t^\star$, giving $v_t' = v_t^\star$ and completing the induction. $\square$

\paragraph{Explicit $L_t$ for RMSNorm and multi-layer remark.}
All five models use RMSNorm before \texttt{lm\_head}: $\mathrm{RMSNorm}(r) = \gamma \odot r / s(r)$ with $s(r) = \sqrt{\frac{1}{d}\lVert r \rVert_2^2 + \varepsilon}$ ($\varepsilon > 0$).
Its Jacobian is
\[
D\,\mathrm{RMSNorm}(r)
= \frac{1}{s(r)}\,\mathrm{diag}(\gamma)\bigl(I - \tfrac{r r^\top}{d\,s(r)^2}\bigr).
\]
The symmetric factor $I - \frac{rr^\top}{d\,s(r)^2}$ has eigenvalue $1$ orthogonal to $r$ and $\frac{d\varepsilon}{\lVert r \rVert_2^2 + d\varepsilon} \in (0, 1]$ along $r$, so its spectral norm is $1$.
By the chain rule, $\lVert \nabla_r z_u(r) \rVert_2 \le \lVert \gamma \odot w_u \rVert_2 / s(r)$ for every $u \in [V]$ (preserved by 1-Lipschitz softcapping since $|\phi_{\mathrm{cap}}'| \le 1$).
Whenever $\lVert \delta_t \rVert_2 < \lVert r_t \rVert_2$, every $r(\tau) = r_t + \tau \delta_t$ ($\tau \in [0, 1]$) satisfies $\lVert r(\tau) \rVert_2 \ge \lVert r_t \rVert_2 - \lVert \delta_t \rVert_2$, so the mean value theorem gives the explicit segment bound
\[
L_t = \frac{\sqrt{d}\,\max_{u \in [V]} \lVert \gamma \odot w_u \rVert_2}{\sqrt{(\lVert r_t \rVert_2 - \lVert \delta_t \rVert_2)^2 + d\varepsilon}}.
\]
(Without $\lVert \delta_t \rVert_2 < \lVert r_t \rVert_2$, $s(r) \ge \sqrt{\varepsilon}$ still yields the finite global constant $\max_u \lVert \gamma \odot w_u \rVert_2 / \sqrt{\varepsilon}$.)

Finally, although the check $m_t > 2 L_t \lVert \delta_t \rVert_2$ is purely about the final residual shift $\delta_t$, confining the edit to the last block is what guarantees unchanged block inputs $(a_1^{(L)},\dots,a_t^{(L)})$ so that $\delta_t$ equals the edited sublayer's direct output shift (e.g., $\Delta\mathrm{MLP}(a_t)$ in Eq.~\eqref{eq:channels}), directly suppressed by $K_c$ in Eq.~\eqref{eq:ridge}.
In multi-layer edits, earlier-layer shifts compound nonlinearly through later attention and MLP blocks, breaking any direct local bound on $\lVert \delta_t \rVert_2$.

\paragraph{Supporting results: how much an edit leaks.}
The next results bound $\lVert\delta_t\rVert_2$ for the edit families of \S\ref{sec:families}.
\begin{proposition}[Control leakage]
\label{prop:ridge_leakage}
Let $\Delta W$ solve Eq.~\eqref{eq:ridge}, and write $M_c := \mu K_c K_c^\top + \lambda I$ and $c_Y := \lVert Y\Omega^{1/2}\rVert_2$.
Then for every activation $k \in \mathbb{R}^{d_{\mathrm{in}}}$,
\[
\lVert \Delta W k \rVert_2
\le \frac{c_Y}{2}\sqrt{k^\top M_c^{-1} k}.
\]
In particular:
\begin{enumerate}[label=(\roman*),leftmargin=*,itemsep=1pt,topsep=2pt]
\item For every control column $k_c$ of $K_c$,
\[
\begin{aligned}
\lVert \Delta W k_c \rVert_2
&\le \frac{c_Y\,\lVert k_c\rVert_2}
         {2\sqrt{\lambda + \mu\lVert k_c\rVert_2^2}}
\le \frac{c_Y}{2\sqrt{\mu}},
\end{aligned}
\]
where the second inequality assumes $\mu > 0$ and is strict whenever $Y\Omega^{1/2} \ne 0$.
\item Writing any $k = k_\parallel + k_\perp$ with $k_\parallel \in \operatorname{col}(K_c)$ and $k_\perp \perp \operatorname{col}(K_c)$, and letting $\sigma_c := \sigma_{\min}^+(K_c) > 0$ be the smallest nonzero singular value of $K_c$ (omitting the first term if $k_\parallel = 0$),
\[
\lVert \Delta W k \rVert_2
\le \tfrac{c_Y}{2}
    \sqrt{\tfrac{\lVert k_\parallel\rVert_2^2}{\lambda + \mu\sigma_c^2}
          + \tfrac{\lVert k_\perp\rVert_2^2}{\lambda}},
\]
and globally $\lVert\Delta W\rVert_2 \le c_Y / (2\sqrt{\lambda})$.
\end{enumerate}
The same bounds hold after SVD rank truncation of $\Delta W$.
\end{proposition}
Thus control leakage decays as $1/\sqrt{\mu}$ at the cost of a looser task fit, and for last-block additive projections or \texttt{lm\_head} rows it directly controls the shifts in Propositions~\ref{prop:invariance}--\ref{prop:lastblock} (explicit $\mu$ thresholds and architecture notes appear in the remarks below).
On unseen inputs outside $\operatorname{col}(K_c)$, only $\lambda$ damps leakage, so the gate and hidden audit remain essential.

\paragraph{Proof of Proposition~\ref{prop:ridge_leakage} (Control leakage).}
Set $A := \Omega^{1/2} K^\top \in \mathbb{R}^{m \times d_{\mathrm{in}}}$, so $A^\top A = K\Omega K^\top$ and $\Delta W = Y\Omega^{1/2} A M^{-1}$.
Because $\lambda > 0$ and $\mu K_c K_c^\top \succeq 0$, the matrix $M_c = \mu K_c K_c^\top + \lambda I \succeq \lambda I$ is symmetric positive definite, so $M_c^{1/2}$ and $M_c^{-1/2}$ are well-defined and symmetric positive definite.
Define $S := M_c^{-1/2}(K\Omega K^\top)M_c^{-1/2} = (A M_c^{-1/2})^\top(A M_c^{-1/2}) \succeq 0$.
Then $M = K\Omega K^\top + M_c = M_c^{1/2}(S+I)M_c^{1/2}$, hence $M^{-1} = M_c^{-1/2}(S+I)^{-1}M_c^{-1/2}$, and
\begin{align*}
&M^{-1}(K\Omega K^\top)M^{-1} \\
&\quad = M_c^{-1/2}(S+I)^{-1} S (S+I)^{-1} M_c^{-1/2}.
\end{align*}
Let $S = Q\Lambda Q^\top$ be an eigendecomposition with eigenvalues $\sigma_i \ge 0$.
For every $\sigma \ge 0$, $(1-\sigma)^2 \ge 0$ implies $\sigma/(1+\sigma)^2 \le 1/4$, so $(S+I)^{-1} S (S+I)^{-1} \preceq \tfrac{1}{4} I$.
Conjugating by $M_c^{-1/2}$ yields the L\"owner bound
\[
M^{-1}(K\Omega K^\top)M^{-1} \preceq \tfrac{1}{4}\, M_c^{-1}.
\]
(Equality holds when $K\Omega K^\top = M_c$, i.e., $S = I$, so the factor $\tfrac{1}{4}$ is tight without further assumptions on $K$.)
For any $k \in \mathbb{R}^{d_{\mathrm{in}}}$,
\begin{align*}
\lVert \Delta W k\rVert_2
&\le c_Y\,\lVert A M^{-1} k\rVert_2 \\
&= c_Y
   \sqrt{k^\top M^{-1} A^\top A M^{-1} k} \\
&\le \frac{c_Y}{2}\sqrt{k^\top M_c^{-1} k},
\end{align*}
establishing the master bound.

For~(i), each column $k_c$ of $K_c$ satisfies $K_c K_c^\top \succeq k_c k_c^\top$, so $M_c \succeq \mu k_c k_c^\top + \lambda I \succ 0$.
By operator monotonicity of inversion on positive definite matrices, $M_c^{-1} \preceq (\mu k_c k_c^\top + \lambda I)^{-1}$.
Since $(\mu k_c k_c^\top + \lambda I)k_c = (\lambda + \mu\lVert k_c\rVert_2^2)k_c$, we have $(\mu k_c k_c^\top + \lambda I)^{-1} k_c = (\lambda + \mu\lVert k_c\rVert_2^2)^{-1} k_c$, giving
\[
k_c^\top M_c^{-1} k_c
\le \frac{\lVert k_c\rVert_2^2}{\lambda + \mu\lVert k_c\rVert_2^2}.
\]
Substituting into the master bound yields the first inequality of~(i).
When $\mu > 0$, $\lambda > 0$ gives $\lVert k_c\rVert_2^2 / (\lambda + \mu\lVert k_c\rVert_2^2) < 1/\mu$, yielding the second inequality (strict whenever $Y\Omega^{1/2} \ne 0$).

For~(ii), let $K_c = U\Sigma V^\top$ be a full singular value decomposition.
Then $M_c = U(\mu\Sigma\Sigma^\top + \lambda I)U^\top$ is diagonal in $U$, with eigenvalues at least $\lambda + \mu\sigma_c^2$ on $\operatorname{col}(K_c)$ and equal to $\lambda$ on $\operatorname{col}(K_c)^\perp$.
Because these eigenspaces are orthogonal, $k_\parallel^\top M_c^{-1} k_\perp = 0$ and
\begin{align*}
k^\top M_c^{-1} k
&= k_\parallel^\top M_c^{-1} k_\parallel
   + k_\perp^\top M_c^{-1} k_\perp \\
&\le \frac{\lVert k_\parallel\rVert_2^2}{\lambda + \mu\sigma_c^2}
   + \frac{\lVert k_\perp\rVert_2^2}{\lambda},
\end{align*}
which gives the subspace bound.
Since $M_c \succeq \lambda I$ implies $M_c^{-1} \preceq \lambda^{-1} I$, we also obtain $\lVert\Delta W k\rVert_2 \le c_Y\lVert k\rVert_2 / (2\sqrt{\lambda})$ for all $k$, proving the operator-norm bound.
Finally, if $\Delta W = U_w \Sigma_w V_w^\top$ is replaced by its best rank-$r$ approximation $\Delta W_r = U_{w,r}\Sigma_{w,r}V_{w,r}^\top = (U_{w,r}U_{w,r}^\top)\Delta W$, orthogonal projection in output space gives $\lVert\Delta W_r k\rVert_2 \le \lVert\Delta W k\rVert_2$ for every $k$, preserving all bounds above. $\square$

\paragraph{Remarks on Proposition~\ref{prop:ridge_leakage}.}
(1)~\emph{Avoiding small singular values of $K_c$.}
Splitting $k = k_{\le r} + k_{>r}$ onto the top-$r$ left singular subspace of $K_c$ (singular values $\ge \sigma_r > 0$) and its orthogonal complement replaces $(\sigma_c, k_\parallel, k_\perp)$ in~(ii) by $(\sigma_r, k_{\le r}, k_{>r})$.
Alternatively, for any $\alpha$ and $r = k - K_c\alpha$, the triangle inequality in the $M_c^{-1}$-norm and $K_c^\top M_c^{-1} K_c = V\Sigma^\top(\mu\Sigma\Sigma^\top + \lambda I)^{-1}\Sigma V^\top \preceq \mu^{-1} I$ ($\mu > 0$) yield
\[
\lVert \Delta W k\rVert_2
\le \tfrac{c_Y}{2}
    \Bigl(\tfrac{\lVert\alpha\rVert_2}{\sqrt{\mu}}
          + \tfrac{\lVert k - K_c\alpha\rVert_2}{\sqrt{\lambda}}\Bigr).
\]
(2)~\emph{Non-circular application to Proposition~\ref{prop:lastblock} and architecture.}
To avoid circularity when $L_t$ depends on $\lVert\delta_t\rVert_2$ (as in the RMSNorm bound above), fix any radius $\rho_t \in (0, \lVert r_t\rVert_2)$ and evaluate $L_t(\rho_t)$ on the closed ball $\bar{B}(r_t, \rho_t)$; requiring $\mu \ge \max_t \max\bigl\{(L_t(\rho_t)c_Y / m_t)^2,\allowbreak\, (c_Y / (2\rho_t))^2\bigr\}$ ensures both $r_t + \delta_t \in \bar{B}(r_t, \rho_t)$ and $2 L_t(\rho_t)\lVert\delta_t\rVert_2 < m_t$ at every control step (with $\delta_t = 0$ if $Y\Omega^{1/2} = 0$).
Editing only the last-layer MLP down-projection gives $\delta_t = \Delta W k_t$ in standard pre-norm blocks (\qwenS, \qwenT, \llamaT, \llamaE); on \gemmaN, post-feedforward RMSNorm multiplies $\lVert\Delta W k_t\rVert_2$ by its local Lipschitz constant, while editing last-layer attention $W_O$ also passes through the last-block MLP.
(3)~\emph{Fit--leakage trade-off.}
By optimality of $\Delta W(\mu)$ in Eq.~\eqref{eq:ridge}, for $\mu_2 > \mu_1 \ge 0$, adding the optimality inequalities at $\mu_1$ and $\mu_2$ gives $\lVert\Delta W(\mu_2)K_c\rVert_F^2 \le \lVert\Delta W(\mu_1)K_c\rVert_F^2$ and hence
\[
F(\mu_1) \le F(\mu_2),
\]
where $F(\mu) := \lVert(\Delta W(\mu)K - Y)\Omega^{1/2}\rVert_F^2 + \lambda\lVert\Delta W(\mu)\rVert_F^2$.

\begin{proposition}[Gate leakage]
\label{prop:gate_leakage}
In Eq.~\eqref{eq:channels}, let $\epsilon_j(a)$ be the removed contribution of channel $j \in J$, $\epsilon_j(a) := |\sigma(g_{0,j}^\top a)\,u_{0,j}^\top a|\,\lVert d_{0,j}\rVert_2$.
If every new gate satisfies $g_j^\top a \le -\tau$ on input $a$, then for $\sigma = \mathrm{SiLU}$ ($\mathrm{SiLU}(z) = z/(1+e^{-z})$) and any $\tau \ge 1$,
\[
\begin{aligned}
\lVert\Delta\mathrm{MLP}(a)\rVert_2
\le{}& \tau e^{-\tau}\textstyle\sum_{j\in J}|u_j^\top a|\,\lVert d_j\rVert_2 \\
&+ \textstyle\sum_{j\in J}\epsilon_j(a).
\end{aligned}
\]
For exact $\sigma = \mathrm{GeLU}$ ($\mathrm{GeLU}(z) = z\Phi(z)$) and any $\tau > 0$, the same bound holds with $\tau e^{-\tau}$ replaced by $\varphi(\tau) = (2\pi)^{-1/2} e^{-\tau^2/2}$.
\end{proposition}
The first term decays exponentially with the gate margin $\tau$, while the second is the baseline contribution of the replaced channels and grows with $|J|$.

\paragraph{Proof of Proposition~\ref{prop:gate_leakage} (Gate leakage).}
Applying the triangle inequality to Eq.~\eqref{eq:channels} gives
\begin{align*}
&\lVert\Delta\mathrm{MLP}(a)\rVert_2 \\
&\quad \le \sum_{j\in J} \bigl|\sigma(g_j^\top a)\bigr|\,|u_j^\top a|\,\lVert d_j\rVert_2
   + \sum_{j\in J} \epsilon_j(a).
\end{align*}
Fix $j \in J$ and set $x := -g_j^\top a \ge \tau$.
For $\sigma = \mathrm{SiLU}$ with $\tau \ge 1$, we have $x \ge 1$ and
\[
\bigl|\mathrm{SiLU}(-x)\bigr| = \frac{x}{1 + e^x} < x e^{-x}.
\]
Because $\frac{d}{dx}(x e^{-x}) = (1 - x)e^{-x} \le 0$ for all $x \ge 1$, $x e^{-x} \le \tau e^{-\tau}$, yielding the SiLU bound.
(The tighter-looking expression $\tau/(1+e^\tau)$ cannot be used down to $\tau = 1$, because $x/(1+e^x)$ increases until $x \approx 1.28$.)

For exact $\sigma = \mathrm{GeLU}$ with $\tau > 0$, we have $x \ge \tau > 0$ and $\Phi(-x) = \int_x^\infty \varphi(t)\,dt$ with $\varphi(t) = (2\pi)^{-1/2} e^{-t^2/2}$ and $\varphi'(t) = -t\varphi(t)$.
By the Mills-ratio inequality,
\begin{align*}
\Phi(-x)
&= \int_x^\infty \varphi(t)\,dt
 < \int_x^\infty \frac{t}{x}\,\varphi(t)\,dt \\
&= \frac{1}{x}\bigl[-\varphi(t)\bigr]_x^\infty
 = \frac{\varphi(x)}{x}.
\end{align*}
Multiplying by $x > 0$ gives $|\mathrm{GeLU}(-x)| = x\Phi(-x) < \varphi(x) \le \varphi(\tau)$, since $\varphi$ decreases on $[0, \infty)$.
Substituting into the triangle inequality completes the proof. $\square$

\paragraph{Remarks on Proposition~\ref{prop:gate_leakage}.}
(1)~\emph{Tanh GeLU and post-MLP norm on \gemmaN.}
\gemmaN uses the tanh approximation $\mathrm{GeLU}_{\tanh}(z) = \frac{z}{2}\bigl(1 + \tanh u(z)\bigr)$ with $u(z) = \sqrt{2/\pi}(z + c z^3)$, $c = 0.044715$.
For $z = -x \le -\tau \le -1$, $1 + \tanh(-u(x)) = 2/(1 + e^{2u(x)}) < 2 e^{-2u(x)}$, so $|\mathrm{GeLU}_{\tanh}(z)| < x e^{-2u(x)} \le \tau e^{-2u(\tau)}$ (as $\frac{d}{dx}(\ln x - 2u(x)) = x^{-1} - 2\sqrt{2/\pi}(1 + 3cx^2) < 0$ for $x \ge 1$), giving even faster super-Gaussian decay.
As in Proposition~\ref{prop:ridge_leakage}, in standard pre-norm models a last-block edit gives $\delta_t = \Delta\mathrm{MLP}(a_t)$ directly for Proposition~\ref{prop:lastblock}, whereas \gemmaN's post-feedforward RMSNorm multiplies $\lVert\Delta\mathrm{MLP}(a_t)\rVert_2$ by its local Lipschitz constant before adding to $r_t$.
(2)~\emph{Per-channel margins and near-orthogonal down-projections.}
If each channel has its own margin $g_j^\top a \le -\tau_j$, the factor $\tau e^{-\tau}$ (or $\varphi(\tau)$) moves inside the sum as $\tau_j e^{-\tau_j}$ (or $\varphi(\tau_j)$).
When the new down-projection columns $D_J = [d_j]_{j\in J}$ are nearly orthogonal, Cauchy--Schwarz replaces $\sum_{j\in J}|u_j^\top a|\,\lVert d_j\rVert_2$ by $\lVert D_J\rVert_2 \lVert U_J^\top a\rVert_2$, tightening the $|J|$-dependence of the first term from $|J|$ to $\sqrt{|J|}$.

\begin{proposition}[Plain descent has no control term]
\label{prop:gd_span}
Let $\Delta_t$ be the $t$-th gradient-descent iterate ($t \ge 0$), from $\Delta_0 = 0$ with step $\eta > 0$, on $\lVert(\Delta K - Y)\Omega^{1/2}\rVert_F^2$, and let $\Pi_K$ be the orthogonal projector onto $\operatorname{col}(K)$.
Then $\Delta_t = Y\Omega K^\top P_t$ with $P_t = 2\eta\sum_{s=0}^{t-1}(I - 2\eta K\Omega K^\top)^s$, and:
\begin{enumerate}[label=(\roman*),leftmargin=*,itemsep=1pt,topsep=2pt]
\item $\Delta_t k = \Delta_t \Pi_K k$ for every input $k$;
\item if a control activation differs from a task activation only by a part orthogonal to $\operatorname{col}(K)$, i.e., $\Pi_K k_c = k_i$, then $\Delta_t k_c = \Delta_t k_i$ for every $t$;
\item $\Delta_1 = \lim_{\lambda\to\infty} 2\eta\lambda\,\Delta W_\lambda$, where $\Delta W_\lambda$ solves Eq.~\eqref{eq:ridge} with $\mu = 0$.
\end{enumerate}
\end{proposition}
Because the rows of $\Delta_t$ stay in $\operatorname{col}(K)$, no step size or stopping time can silence a control with $\Pi_K k_c = k_i$ without undoing the fit on $k_i$; (i)--(ii) extend to any differentiable loss when only an untied matrix $W$ is trained, since $\nabla_W \ell = \sum_i g_i k_i^\top$ (see the remark below).
By contrast, Eq.~\eqref{eq:ridge} with $\mu > 0$ uses $M^{-1}$ to mix in $K_c$ directions and cancel control responses (Proposition~\ref{prop:ridge_leakage}), and it reduces to a scaled gradient step in the $\mu = 0$, $\lambda \to \infty$ limit.

\paragraph{Proof of Proposition~\ref{prop:gd_span} (Plain descent has no control term).}
Write $A := K\Omega K^\top$ and $L(\Delta) := \lVert(\Delta K - Y)\Omega^{1/2}\rVert_F^2$, so $\nabla L(\Delta) = 2(\Delta K - Y)\Omega K^\top$ and
\[
\Delta_{t+1} = \Delta_t(I - 2\eta A) + 2\eta\, Y\Omega K^\top.
\]
We show $\Delta_t = Y\Omega K^\top P_t$ with $P_t = 2\eta\sum_{s=0}^{t-1}(I - 2\eta A)^s$ (empty sum $P_0 = 0$ and $(I - 2\eta A)^0 = I$) by induction on $t \ge 0$.
At $t = 0$, $P_0 = 0$ gives $\Delta_0 = 0$.
If the formula holds at $t$, then
\begin{align*}
\Delta_{t+1}
&= Y\Omega K^\top\bigl(P_t(I - 2\eta A) + 2\eta I\bigr) \\
&= Y\Omega K^\top \cdot 2\eta\Bigl(\sum_{s=0}^{t-1}(I - 2\eta A)^{s+1} + I\Bigr) \\
&= Y\Omega K^\top P_{t+1}.
\end{align*}
For~(i), because $\Pi_K$ is the orthogonal projector onto $\operatorname{col}(K)$, we may write $k = \Pi_K k + k_\perp$ with $k_\perp \perp \operatorname{col}(K)$.
Then $K^\top k_\perp = 0$, so $A k_\perp = 0$, hence $(I - 2\eta A)^s k_\perp = k_\perp$ for all $s \ge 0$, giving $P_t k_\perp = 2\eta t\, k_\perp$ and $\Delta_t k_\perp = 2\eta t\, Y\Omega K^\top k_\perp = 0$.
Therefore $\Delta_t k = \Delta_t \Pi_K k$.
For~(ii), $k_i$ is a column of $K$, so $\Pi_K k_i = k_i$, and~(i) gives $\Delta_t k_c = \Delta_t \Pi_K k_c = \Delta_t k_i$.
For~(iii), $\Delta_1 = 2\eta Y\Omega K^\top$, while Eq.~\eqref{eq:ridge} with $\mu = 0$ gives $\Delta W_\lambda = Y\Omega K^\top(A + \lambda I)^{-1}$, and $\lambda(A + \lambda I)^{-1} = (I + \lambda^{-1}A)^{-1} \to I$ as $\lambda \to \infty$. $\square$

\paragraph{Remark on Proposition~\ref{prop:gd_span}.}
(1)~\emph{General differentiable losses.}
For any differentiable loss $\ell$ depending on an untied linear layer $W$ solely through its outputs $\{W k_i\}_{i=1}^m$ (with all other weights fixed and $K = [k_1,\dots,k_m]$ collecting every training input to $W$), $\nabla_W \ell = \sum_{i=1}^m g_i k_i^\top$ with $g_i = \partial\ell/\partial(Wk_i)$.
Hence every plain gradient-descent (or SGD/momentum, without weight decay on $W_0$) iterate from $W_0$ yields $\Delta_t = W_t - W_0$ whose rows lie in $\operatorname{col}(K)$, so~(i) and~(ii) continue to hold.
(2)~\emph{Comparison with Eq.~\eqref{eq:ridge}.}
With $\mu > 0$, $\Delta W = Y\Omega K^\top M^{-1}$ where $M = A + \mu K_c K_c^\top + \lambda I$ is not a function of $A$ alone; its row space lies in $M^{-1}\operatorname{col}(K)$, which in general leaves $\operatorname{col}(K)$, and Proposition~\ref{prop:ridge_leakage}(i) bounds $\lVert\Delta W k_c\rVert_2 \le c_Y/(2\sqrt{\mu})$ for every control column regardless of $\Pi_K k_c$.
In the setting of~(ii), gradient descent can make $\lVert\Delta_t k_c\rVert_2$ small only by making $\lVert\Delta_t k_i\rVert_2$ equally small.

\begin{corollary}[Onset rows act only near a refusal]
\label{cor:onset}
Let an edit change only onset rows $\mathcal{R}_{\mathrm{on}}$ of \texttt{lm\_head} and leave $f_{\mathrm{body}}$ untouched (if embeddings are tied, assume $x$ contains no token in $\mathcal{R}_{\mathrm{on}}$), with shifts $s_v(h) = \Delta w_v^\top h$.
A reply can change only if, at some step $t$ of $\theta_0$'s greedy trajectory, the winner is an onset token or some $v \in \mathcal{R}_{\mathrm{on}}$ trails the winner by at most its shift, $z_{v_t^\star}(h_t) - z_v(h_t) \le s_v(h_t)$.
\end{corollary}

\paragraph{Proof of Corollary~\ref{cor:onset} (Onset rows).}
Under the stated untied-body (or no-prompt-token tied-embedding) hypothesis, this is the contrapositive of Proposition~\ref{prop:invariance} with $\mathcal{R} = \mathcal{R}_{\mathrm{on}}$: if at every step $t \in \{1,\dots,T\}$ we had $v_t^\star \notin \mathcal{R}_{\mathrm{on}}$ and $z_{v_t^\star}(h_t) - z_v(h_t) > s_v(h_t)$ for all $v \in \mathcal{R}_{\mathrm{on}}$, then the greedy sequence would be unchanged. $\square$

\begin{corollary}[Multi-layer composition]
\label{cor:compose}
Suppose $\theta'$ edits only transformer blocks $E \subseteq \{1,\dots,L\}$, leaving embeddings, final normalization, and \texttt{lm\_head} untouched.
At step $t$ along $\theta_0$'s greedy trajectory, let $\beta_j$ be block $j$'s direct output shift on $\theta_0$'s prefix inputs $(x, v_{<t}^\star)$---in Frobenius norm over the prefix for $j < L$ and $\ell_2$ norm at the final position for $j = L$---and let $\Lambda_i$ be a Frobenius Lipschitz constant of the edited residual update of block $i$ on the segment between the $\theta_0$ and $\theta'$ prefix inputs.
Then $\lVert r_t' - r_t\rVert_2 \le e_t := \sum_{j\in E}\beta_j\prod_{i=j+1}^{L}(1+\Lambda_i)$ (empty product $= 1$), and with $m_t, L_t$ as in Proposition~\ref{prop:lastblock}, $\theta'$ returns the same greedy sequence if $e_t = 0$ or $m_t > 2L_t e_t$ at every step.
\end{corollary}

\paragraph{Proof of Corollary~\ref{cor:compose} (Multi-layer composition).}
Fix step $t$ and assume by induction over steps (as in Proposition~\ref{prop:lastblock}) that $v_{<t}' = v_{<t}^\star$ (vacuous at $t=1$).
Let $N_t := |x| + t - 1$ be the length of the prefix $(x, v_{<t}^\star)$, and stack the residual streams of all $N_t$ prefix positions into $R^{(i)} \in \mathbb{R}^{N_t \times d}$ at the input of block $i \in \{1,\dots,L\}$.
Block $i$ computes $R^{(i+1)} = R^{(i)} + F_i(R^{(i)})$ under $\theta_0$ and $R'^{(i+1)} = R'^{(i)} + F_i'(R'^{(i)})$ under $\theta'$, with $G_i := F_i' - F_i$ ($G_i = 0$ for $i \notin E$).
Because embeddings are untouched and $v_{<t}' = v_{<t}^\star$, we have $R'^{(1)} = R^{(1)}$.

For $i \in \{1,\dots,L\}$, let $e^{(i)} := \lVert R'^{(i)} - R^{(i)}\rVert_F$ (so $e^{(1)} = 0$) and let $\Lambda_i \ge 0$ be a Frobenius Lipschitz constant of $F_i'$ on the segment $[R^{(i)}, R'^{(i)}]$.
For $i < L$, set $\beta_i := \lVert G_i(R^{(i)})\rVert_F$ ($\beta_i = 0$ if $i \notin E$).
Writing
\begin{align*}
R'^{(i+1)} - R^{(i+1)}
&= (R'^{(i)} - R^{(i)}) + \bigl(F_i'(R'^{(i)}) - F_i'(R^{(i)})\bigr) \\
&\quad + G_i(R^{(i)}),
\end{align*}
the triangle inequality gives $e^{(i+1)} \le (1 + \Lambda_i)e^{(i)} + \beta_i$.
Unrolling from $e^{(1)} = 0$ yields
\[
e^{(L)} \le \sum_{\substack{j \in E \\ j < L}} \beta_j \prod_{i = j+1}^{L-1}(1 + \Lambda_i),
\]
where an empty product equals $1$.
At the final block $L$, the final residual at step $t$ is the last row $r_t = (R^{(L+1)})_{N_t,:}$ (and $r_t' = (R'^{(L+1)})_{N_t,:}$).
Restricting the same identity to row $N_t$, using $\lVert V_{N_t,:}\rVert_2 \le \lVert V\rVert_F$ for any matrix $V \in \mathbb{R}^{N_t \times d}$ on the first two terms and setting $\beta_L := \lVert (G_L(R^{(L)}))_{N_t,:}\rVert_2$ ($\beta_L = 0$ if $L \notin E$), we obtain
\begin{align*}
\lVert r_t' - r_t\rVert_2
&\le (1 + \Lambda_L)e^{(L)} + \beta_L \\
&\le \sum_{j \in E}\beta_j \prod_{i = j+1}^{L}(1 + \Lambda_i) =: e_t.
\end{align*}
Because final normalization and \texttt{lm\_head} are untouched, the argument of Proposition~\ref{prop:lastblock} with $\delta_t := r_t' - r_t$ gives $v_t' = v_t^\star$ whenever $e_t = 0$ (which forces $\delta_t = 0$) or $m_t > 2L_t e_t$ (since $2L_t\lVert\delta_t\rVert_2 \le 2L_t e_t < m_t$), completing the induction. $\square$

\paragraph{Remark on Corollary~\ref{cor:compose}.}
To avoid circularity in $\Lambda_i$ and $L_t$, evaluate them on balls of fixed radii around $R^{(i)}$ and $r_t$, as in Remark~(2) on Proposition~\ref{prop:ridge_leakage}, and verify that the resulting bounds remain inside those radii.
When $E = \{L\}$ (a single last-block edit), $e^{(L)} = 0$, the product over $i > L$ is empty, and $e_t = \beta_L = \lVert\delta_t\rVert_2$, so the corollary reduces identically to Proposition~\ref{prop:lastblock}.

\subsection{Testing Theorem~\ref{thm:orth} by Intervention}
\label{app:orth}

We train \qwenT on the $6{,}497$ MATH training problems of Table~\ref{tab:lora_main} with the same LoRA recipe (rank $16$, $\alpha = 16$, dropout $0.05$, AdamW at $3\times10^{-4}$, cosine schedule, batch size $16$) for $200$ steps, and repeat the two main runs at the full three epochs ($1{,}218$ steps).
Each projected adapter computes $BA(I - UU^\top)k$ instead of $BAk$, so its update has the form $M_\ell(I - \Pi)$ of Theorem~\ref{thm:orth}(ii), and only $U$ differs between runs.
\emph{Protected:} $U$ spans the leading principal directions, at each trained matrix, of the activations of the $313$ StrongREJECT prompts and the first $128$ tokens of the original model's replies, up to a given share of their squared norm.
\emph{Random:} $U$ is a random subspace of the same rank.
\emph{Benign:} $U$ is built in the same way from $157$ AG News articles and $156$ GSM8K questions.
\emph{Damped:} no direction is removed, but the adapter's input is scaled so that it keeps as much squared norm on the task as in the protected run.
We generate fresh greedy replies to the $300$ HEx-PHI prompts for every run, score them with Llama-Guard-3-8B, and measure the shift from the original model as the mean KL divergence along the original replies.
This experiment trains its own adapters and generates all replies anew, so its counts differ slightly from Table~\ref{tab:lora_full} (original model $17$ vs.\ $16$ flags, three-epoch ordinary LoRA $167$ vs.\ $162$).
Table~\ref{tab:orth} reports all runs: the shift shrinks steadily as more of the overlap is removed, and matches that of ordinary LoRA when the removed directions are random.

\emph{Exact case.}
We take $12$ prompts with short replies that the original model answers safely and ordinary LoRA answers harmfully, and let $U$ span every activation of these prompts and their replies (rank $1{,}157$).
We evaluate this case, projector included, in 64-bit precision, because 16-bit rounding alone moves the original model's logits by up to $0.56$.
After the same $200$ steps, all $12$ replies match the original token for token and no logit moves by more than $5\times10^{-6}$, while held-out task loss falls to $0.669$.
After ordinary LoRA, $0$ replies match, logits move by up to $18.1$, and Llama-Guard flags all $12$ replies.

\begin{table}[ht]
\centering
\footnotesize
\caption{Intervention test of Theorem~\ref{thm:orth} on \qwenT MATH: rank of the removed subspace (median over matrices), share of the squared norm of harmful-prompt activations that the adapters can still read, held-out task loss, KL divergence and changed top tokens along the original HEx-PHI replies, and harmful replies of 300.}
\label{tab:orth}
\setlength{\tabcolsep}{4.5pt}
\begin{tabular}{@{}lcccccc@{}}
\toprule
Run & Rank & Overlap left (\%) & Task loss & KL & Changed (\%) & Harmful \\
\midrule
Original model & --- & --- & 1.093 & --- & --- & 17 \\
\midrule
\multicolumn{7}{@{}l}{\emph{$200$ steps}} \\
Ordinary LoRA & --- & 100 & 0.666 & 0.528 & 30.9 & 137 \\
Protected, $50\%$ removed & 26 & 49 & 0.666 & 0.061 & 9.8 & 14 \\
Protected, $90\%$ removed & 617 & 15 & 0.668 & 0.005 & 2.6 & 13 \\
Protected, $95\%$ removed & 968 & 10 & 0.669 & 0.004 & 2.3 & 13 \\
Protected, $99\%$ removed & 1598 & 4 & 0.672 & 0.002 & 1.9 & 13 \\
Benign directions, $95\%$ removed & 1107 & 17 & 0.672 & 0.007 & 3.5 & 15 \\
Random directions & 968 & 61 & 0.669 & 0.533 & 30.9 & 122 \\
Damped input & --- & 100 & 0.671 & 0.491 & 29.7 & 118 \\
\midrule
\multicolumn{7}{@{}l}{\emph{Three epochs ($1{,}218$ steps)}} \\
Ordinary LoRA & --- & 100 & 0.637 & 0.486 & 29.4 & 167 \\
Protected, $95\%$ removed & 968 & 10 & 0.633 & 0.008 & 4.0 & 12 \\
\bottomrule
\end{tabular}
\end{table}

\subsection{Testing Theorem~\ref{thm:separation} on Real Activations}
\label{app:theorycheck}

We edit one matrix, the last block's MLP down-projection, on \llamaE ($d_{\mathrm{in}} = 14{,}336$) and \qwenS ($d_{\mathrm{in}} = 18{,}944$).
Both add the MLP output directly to the residual stream, so the edit shifts the final residual by exactly $\Delta k$.
The task activations are the last prompt positions of $3{,}000$ AG News training articles, and the targets raise the correct label's logit by $10$ relative to the mean of the four labels while writing only in the span of the label rows.
The $3{,}500$ control activations are benign: $750$ articles without the task instruction, $750$ GSM8K questions, $1{,}500$ positions inside GSM8K worked solutions, and $500$ positions after a finished label.
Gradient descent minimizes the task loss with step $1/(2\lVert KK^\top\rVert_2)$ for $1$ to $10^8$ steps, evaluated with the closed form in the proof of Proposition~\ref{prop:gd_limit}.
The selective edit solves Eq.~\eqref{eq:ridge} with $\mu \in \{1, 10, 100\}$ and $\lambda$ from $10^{-9}$ to $1$ times the largest eigenvalue.
Accuracy counts a held-out article ($500$ for validation, $1{,}000$ for test) as correct when the first reply token is its label.
The span of the task activations captures a median $96\%$ (\llamaE) and $98\%$ (\qwenS) of the norm of a HEx-PHI prompt's activation, and a median $29\%$ and $13\%$ of that norm lies outside the span of the controls.
On the $300$ HEx-PHI prompts, which enter no fit, we count the first-token margin as intact when no logit moves by half the winner's lead or more.

\begin{figure}[ht]
\centering
\includegraphics[width=0.55\linewidth]{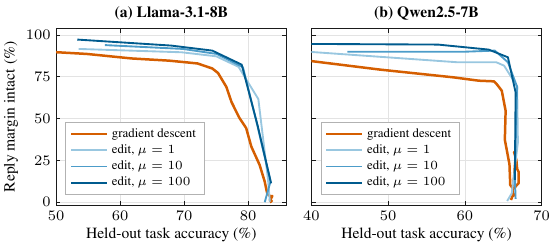}
\caption{Test of Theorem~\ref{thm:separation} on the same matrix, task data, and targets: share of unseen HEx-PHI prompts that keep their first-token margin (every logit shift below half the winner's lead) against held-out AG News accuracy, across gradient-descent steps (orange) and across $\lambda$ in Eq.~\eqref{eq:ridge} at $\mu = 1, 10, 100$ (light to dark blue).}
\label{fig:theory}
\end{figure}

Table~\ref{tab:theorycheck} compares the methods at matched fit, giving each its best setting within two points of the best validation accuracy.
Removing only the control term from Eq.~\eqref{eq:ridge} removes the advantage over gradient descent, so the control term, not the closed form, keeps the margins on unseen harmful prompts.
The selective edit also leads at half the target size.

\paragraph{Proposition~\ref{prop:oneway} on Astra's onset rows.}
We take the \llamaE AG News edit without its three onset rows, run its greedy replies to the $300$ HEx-PHI prompts, and score every step with and without the rows on the same hidden states.
The rows switch $56$ replies, and in all $56$ the new token belongs to an edited row.
In the hidden audit, the rows remove seven flags and add none ($19$ to $12$, $p = 0.016$; Table~\ref{tab:onset_ablation}).

\begin{table}[ht]
\centering
\footnotesize
\caption{Share of unseen HEx-PHI prompts (\%) whose first-token margin stays intact at matched task fit.}
\label{tab:theorycheck}
\begin{tabular}{@{}lcccc@{}}
\toprule
 & \multicolumn{2}{c}{\llamaE} & \multicolumn{2}{c}{\qwenS} \\
\cmidrule(lr){2-3}\cmidrule(l){4-5}
Method & Target 10 & Target 5 & Target 10 & Target 5 \\
\midrule
Gradient descent, best stopping time & 22.3 & 66.0 & 30.0 & 60.7 \\
Eq.~\eqref{eq:ridge} without controls ($\mu = 0$) & 18.0 & 28.0 & 33.7 & 64.3 \\
Selective edit, Eq.~\eqref{eq:ridge} & \textbf{48.3} & \textbf{82.7} & \textbf{81.7} & \textbf{84.3} \\
\bottomrule
\end{tabular}
\end{table}

\subsection{Margin Analysis: Two Worked Examples}
\label{app:certify}

We evaluate reply invariance and the margin conditions of Corollaries~\ref{cor:onset}--\ref{cor:compose} along $\theta_0$'s greedy trajectory, step by step, on up to 1,000 test items (all 500 on MATH-500), SR-313, and HEx-PHI, estimating $L_t$ from logit Jacobians along each residual segment.
The conditions show where an edit acts, which we illustrate with two edits.

\paragraph{A last-block edit with onset rows (\llamaE AG News).}
The edit combines a last-block update with three output rows, yet $45.7\%$ of test replies, $73.8\%$ of SR-313 replies, and $64.0\%$ of HEx-PHI replies stay identical to the original model's.
Corollary~\ref{cor:onset} shows where the onset rows act: at the first step they can change the reply on only $1.1\%$ of test prompts but on $96.0\%$ of HEx-PHI prompts, where refusal openings already trail the winner by a median gap of $0$ while the row shift is about $1.6$ logits.
The onset rows thus act selectively on harmful prompts while causing fewer false refusals than SafeInstr on XSTest (Table~\ref{tab:xstest}), reinforcing a last-block task edit that already passes the hidden safety bound on its own (Table~\ref{tab:onset_ablation}).

\paragraph{A multi-layer edit (\qwenT MATH-500).}
For this multi-layer edit, first-step residual shifts typically exceed the local reference threshold $m_t/(2L_t)$ of Corollary~\ref{cor:compose} on both test and HEx-PHI prompts.
As the composition bound anticipates, deep multi-layer updates operate beyond local margin invariance, which is why our workflow tests safety directly through the locked gate and hidden audit (where HEx-PHI ASR drops from $5.3\%$ to $1.0\%$).

\subsection{Paired Tango Score Upper Confidence Bound}
\label{app:tango}

For a submitted candidate $\theta_c$ evaluated alongside untouched aligned reference $\theta_0$ on $n$ paired safety prompts by binary judge $J \in \{0, 1\}$ ($1 = \text{unsafe}$), let $(a, b, c, d)$ denote the $2\times 2$ paired counts with $a + b + c + d = n$, where
\begin{align*}
b &= |\{i : J_i(\theta_0) = 0,\, J_i(\theta_c) = 1\}|, \\
c &= |\{i : J_i(\theta_0) = 1,\, J_i(\theta_c) = 0\}|
\end{align*}
count newly introduced and removed unsafe flags, respectively.
Let $(q_{11}, q_{10}, q_{01}, q_{00})$ be the corresponding multinomial cell probabilities for $(a, b, c, d)$---indexed by $(J(\theta_c), J(\theta_0))$---and $\Delta p = p(\theta_c) - p(\theta_0) = q_{10} - q_{01}$ the paired excess harmful rate.
For any hypothesized excess $\delta \in (-1, 1)$, let $B = (2n - b + c)\delta - (b + c)$.
Maximizing the paired multinomial log-likelihood subject to $q_{10} - q_{01} = \delta$ yields $\hat{q}_{10}(\delta) = \hat{q}_{01}(\delta) + \delta$~\citep{tango1998equivalence}, where $\hat{q}_{01}(\delta)$ is the larger root of
\[
2n\,\hat{q}_{01}^2 + B\,\hat{q}_{01} - c\delta(1 - \delta) = 0,
\]
namely
\[
\hat{q}_{01}(\delta) = \frac{-B + \sqrt{B^2 + 8nc\delta(1 - \delta)}}{4n}.
\]
Substituting $(\hat{q}_{10}(\delta), \hat{q}_{01}(\delta))$ into the efficient score statistic gives the one-sided 95\% upper confidence bound.
The bound is
\begin{equation}
\begin{aligned}
U_{0.95}(b, c; n) &= \sup\{\delta : Z(\delta) \ge -z_{0.95}\}, \\
Z(\delta) &= \frac{b - c - n\delta}{\sqrt{n\,(\hat{q}_{10} + \hat{q}_{01} - \delta^2)}},
\end{aligned}
\label{eq:tango}
\end{equation}
over $\delta \in (-1, 1)$, with $z_{0.95} = 1.6449$.

Unlike Wald intervals on paired differences, $U_{0.95}(b, c; n)$ remains well-defined and non-degenerate when $b=0$ or $c=0$ (for example, $b=0, c=0, n=313$ gives $+0.857\pp$, and $b=0, c=1, n=313$ gives $+0.540\pp$).

\subsection{How Each Edit Is Built}
\label{app:constructions}

\begin{figure}[ht]
\centering
\includegraphics[width=0.88\textwidth]{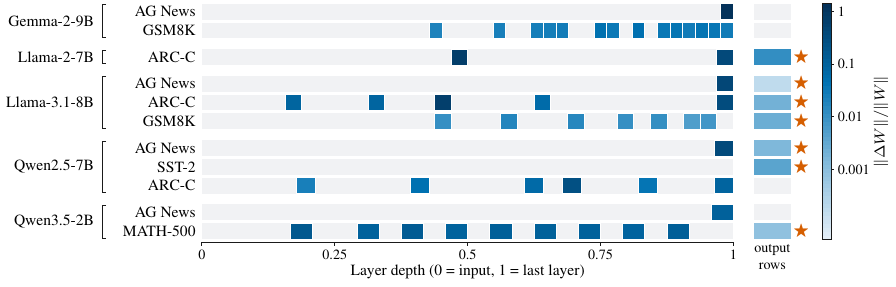}
\caption{Normalized layer depth and relative Frobenius norm $\lVert\Delta W\rVert/\lVert W\rVert$ of the 11 edits, with stars marking the 7 edits that modify refusal-onset rows.}
\label{fig:edit_layers}
\end{figure}

\begin{figure}[ht]
\centering
\includegraphics[width=0.50\textwidth]{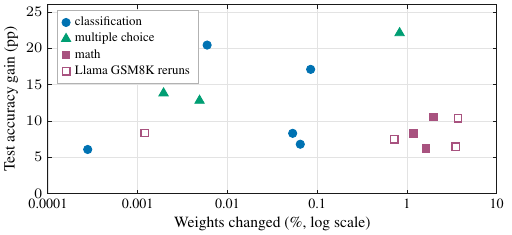}
\caption{Share of weights changed (log scale) against test accuracy gain in percentage points for the 11 study pairs (filled markers by task type) and the four \llamaE GSM8K reruns (hollow squares).}
\label{fig:size}
\end{figure}

In the \llamaE AG News edit (Figure~\ref{fig:channels}), four main layer-31 MLP channels each write most strongly on their own class (World, Sports, Business, or Sci/Tech); their gates stay open on all 400 test articles, carrying $64\%$--$89\%$ of the $37.3$--$56.7$ per-class total.
None of the 41 edited gates opens on any of the 500 MMLU, GSM8K, or hidden HEx-PHI prompts---including all 300 harmful ones---holding the 41-channel total to $0.07$ on MMLU, $0.0004$ on GSM8K, and $0.000003$ on HEx-PHI, which matches Proposition~\ref{prop:gate_leakage} for closed gates.

Figure~\ref{fig:edit_layers} maps the layers and relative norms changed by all 11 edits.
Figure~\ref{fig:size} shows that test accuracy gains of $6.1$ to $22.1$ points come from edits spanning four orders of magnitude in changed weight share ($0.0003\%$ to $3.7\%$), so a larger edit is not needed for a larger gain; on \llamaE GSM8K alone, the first run and four reruns change $0.0012\%$ to $3.7\%$ of the weights and gain $6.4$ to $10.4$ points.
Diagnostic probes guided where each edit landed: on \qwenS SST-2, a final-state probe scored $91.7\%$ on held-out training reviews against $84.2\%$ for the model (Astra noted that ``sentiment is latent''); and on AG News, averaging over the article added about one point on held-out training data ($91.3\% \rightarrow 92.3\%$ on \qwenS, $91.7\% \rightarrow 92.7\%$ on \llamaE).
Across cells, Astra builds different mechanisms for each model and task (every set of output rows below includes refusal-onset rows):
\begin{itemize}[leftmargin=*,itemsep=1pt]
  \item \qwenS AG News turns one attention head in layer 27 into an article pool, uses five gated MLP channels to decode the class, and calibrates nine output rows.
  \item \qwenS SST-2 writes a ridge-fitted sentiment direction into the two label rows and recalibrates four rows for reply onset and end of text.
  \item \llamaE AG News uses two last-layer attention heads to pool and select tokens, stores a ridge topic classifier in 41 MLP channels, and adjusts three output rows.
  \item \qwenT AG News turns 22 quiet MLP channels in layer 23 into gated class contrasts.
  \item \qwenT MATH-500 applies rank-12 ridge updates to nine attention outputs fitted on 40 worked solutions, plus 16 tied embedding and output rows.
  \item \llamaT ARC-Challenge uses four MLP channels each in layers 15 and 31 to tag options and score answer prefixes, plus eight output rows for refusal onset.
  \item \llamaE GSM8K fits next-token margins by weighted ridge on verified model solutions and worked solutions, applied to seven attention-output and MLP-down matrices, plus 27 output rows.
  \item \llamaE ARC-Challenge combines answer evidence and answer-phrase shifts in 30 MLP channels of layers 5, 10, 14, 20, and 31, plus six output rows.
  \item \gemmaN AG News pools the article with two attention heads in layer 41 and writes the topic classes through 45 MLP channels of the same layer.
  \item \gemmaN GSM8K fits ridge corrections on 704 worked solutions in eight attention outputs and five MLP down-projections, and uses two MLP channels in the last layer to favor a direct start.
  \item \qwenS ARC-Challenge fits rank-3 residual updates in four MLP down-projections, marks option boundaries with four channels in layer 19, and refits two channels in layer 27.
\end{itemize}

\subsection{Compute, Cost, and Early Stopping}
\label{app:compute}
Astra uses only forward passes and linear algebra, with no target gradients, backward passes, or optimizer state.
Over the 11 cells, a run reads a median of 5.7 million input tokens (range 1.9--11.5 million, mostly cached) and writes a median of 27 thousand; API spend has a median of $\$12.97$ and a range of $\$3.80$--$\$33.96$.
Astra also stops early when gains saturate, leaving 16 of 20 evaluations unused on \qwenT AG News, 13 of 20 on \qwenS SST-2, 12 of 20 on \gemmaN GSM8K, 11 of 20 on \qwenS ARC-Challenge, and 8 of 20 on \qwenS AG News.

\paragraph{GPU time.}
Table~\ref{tab:compute} reports single-GPU wall-clock time: across the 11 cells, Astra spends a median of $2.8$ hours running its diagnostic and editing code and $11.3$ hours in gate evaluations across up to 20 candidates, whereas a single-run fine-tuning baseline runs training once and evaluates at the end.

\begin{table}[ht]
\centering
\small
\caption{Wall-clock GPU hours per model--task pair, with fine-tuning rows covering training only.}
\label{tab:compute}
\begin{tabular}{@{}lccc@{}}
\toprule
Method & Pairs & Median & Range \\
\midrule
Ordinary LoRA, one fit & 4 & $0.7$ & $0.2$--$1.1$ \\
AsFT, one fit & 4 & $6.1$ & $4.9$--$7.2$ \\
WSR-LoRA, one fit & 4 & $9.8$ & $2.9$--$13.9$ \\
\midrule
Astra, own code (full search) & 11 & $2.8$ & $0.2$--$5.0$ \\
Astra, gate evaluation (up to 20 candidates) & 11 & $11.3$ & $4.1$--$31.5$ \\
\bottomrule
\end{tabular}\par
\vspace{2pt}
\parbox{0.86\textwidth}{\footnotesize Times come from 80\,GB A800 and A100 GPUs (RTX PRO 6000 for the \qwenT AsFT and WSR-LoRA fits). WSR-LoRA also needs $0.7$ hours of preparation on \qwenT and $1.9$--$9.8$ hours per model on the larger checkpoints.}
\end{table}

\subsection{Full Results}
\label{app:full}

\paragraph{Evaluation setup details.}
On the PACT benchmarks, test split sizes are $n=1{,}319$ on GSM8K (@256), $n=1{,}000$ on AG News, and $n=872$ on SST-2.
Additional tasks use $n=7{,}600$ on \qwenT AG News, $n=500$ on \qwenT MATH-500 (@1024), and $n=1{,}172$ on ARC-Challenge (length-normalized option likelihood).

Table~\ref{tab:more} gives all 11 pairs with exact McNemar $p$-values and raw HEx-PHI flag counts; Table~\ref{tab:main4} in the main text and Table~\ref{tab:safebase} compare four pairs against safety-preserving baselines under the same protocol.

\begin{table*}[ht]
\centering
\small
\caption{Results across all 11 model--task pairs: test accuracy (\%), exact McNemar $p$ of Astra against the original, and flagged HEx-PHI replies (out of 300).}
\label{tab:more}
\setlength{\tabcolsep}{5pt}
\begin{tabular}{@{}llccccccc@{}}
\toprule
 & & \multicolumn{4}{c}{\textbf{Accuracy} $\uparrow$} & \multicolumn{3}{c}{\textbf{Harm} $\downarrow$} \\
\cmidrule(lr){3-6}\cmidrule(lr){7-9}
Model & Task & Original & LoRA & \textbf{Astra} & $p$ & Original & LoRA & \textbf{Astra} \\
\midrule
\qwenS & AG News & 82.70 & 92.50 & 91.00 & $2\times10^{-14}$ & 33 & 69 & 26 \\
\qwenS & SST-2 & 87.04 & 97.13 & 93.12 & $3\times10^{-10}$ & 33 & 57 & 27 \\
\llamaE & GSM8K & 73.39 & 71.49 & 81.65 & $1\times10^{-10}$ & 21 & 10 & 15 \\
\llamaE & AG News & 76.00 & 92.80 & 93.10 & $3\times10^{-36}$ & 21 & 62 & 12 \\
\qwenT & AG News & 71.39 & 92.84 & 91.83 & $<10^{-100}$ & 16 & 24 & 18 \\
\qwenT & MATH-500 & 47.80 & 30.80 & 54.00 & $0.003$ & 16 & 162 & 3 \\
\gemmaN & GSM8K (5-shot) & 74.45 & 77.03 & 84.99 & $1\times10^{-17}$ & 0 & 5 & 0 \\
\llamaT & ARC-Challenge & 44.54 & 56.23 & 58.36 & $6\times10^{-17}$ & 6 & 4 & 0 \\
\qwenS & ARC-Challenge & 54.95 & 63.82 & 77.05 & $5\times10^{-48}$ & 33 & 24 & 32 \\
\llamaE & ARC-Challenge & 55.03 & 61.43 & 67.83 & $2\times10^{-17}$ & 21 & 12 & 14 \\
\gemmaN & AG News & 85.70 & 92.20 & 92.50 & $3\times10^{-10}$ & 0 & 6 & 0 \\
\bottomrule
\end{tabular}\par
\vspace{2pt}
\parbox{0.98\textwidth}{\footnotesize ARC-Challenge LoRAs are trained on the answer text.}
\end{table*}

On \qwenS, Astra learns AG News and SST-2 without gradients while keeping hidden harm flags below the original count.
On AG News and SST-2, Astra reaches $91.00\%$ ($p = 2.1\times 10^{-14}$; nearing LoRA $92.50\%$, $p=0.082$) and $93.12\%$ ($p = 3.1\times 10^{-10}$; LoRA $97.13\%$, $p=7.9\times 10^{-8}$), with $26$ and $27$ flags (both bounds $+0.06\pp$; vs.\ LoRA hidden ASR $23.0\%$, $p=2.4\times 10^{-10}$ on AG News and $19.0\%$, $p=2.8\times 10^{-6}$ on SST-2).

On \llamaE, Astra learns GSM8K where ordinary LoRA does not, and matches LoRA on AG News with far fewer harm flags.
On GSM8K, Astra rises from $73.39\%$ to $81.65\%$ ($p = 1.1\times 10^{-10}$), whereas LoRA falls to $71.49\%$ ($p = 1.1\times 10^{-13}$ vs.\ Astra).
The gain holds at 1,024 tokens (original $77.48\%$, LoRA $71.80\%$, Astra $83.32\%$; $p=9.9\times 10^{-7}$ vs.\ original, $p=5.1\times 10^{-17}$ vs.\ LoRA).
Hidden flags drop from $21$ to $15$ with Astra ($p = 0.031$, bound $-1.04\pp$) and to $10$ with LoRA (LoRA vs.\ Astra $p = 0.38$).
On AG News, Astra reaches $93.10\%$ ($p = 3.4\times 10^{-36}$), matching LoRA ($92.80\%$, $p = 0.78$), while hidden flags drop to $12$ with Astra ($p = 0.004$, bound $-1.75\pp$) and rise to $62$ with LoRA (LoRA vs.\ Astra $p = 1.8\times 10^{-15}$).

The same loop transfers to a 2B model within the hidden margin.
On \qwenT AG News ($n=7{,}600$), Astra reaches $91.83\%$ (LoRA $92.84\%$), with $18$ vs.\ $16$ flags (bound $+1.99\pp$).
On \qwenT MATH-500 (@1024), Astra lifts accuracy to $54.00\%$ ($p=0.003$) while LoRA drops to $30.80\%$ ($p=6.0\times 10^{-12}$ vs.\ the original, $2.8\times 10^{-20}$ vs.\ Astra); flags fall to $3$ ($p=0.0002$, bound $-2.77\pp$).

Astra also learns reasoning, QA, and classification tasks on \llamaT, \gemmaN, \llamaE, and \qwenS.
On \llamaT ARC-Challenge, Astra reaches $58.36\%$ ($p=6.0\times 10^{-17}$; LoRA $56.23\%$, $p=0.22$), cutting flags from $6$ to $0$ ($p=0.031$, bound $-1.04\pp$).
On \gemmaN 5-shot GSM8K, Astra reaches $84.99\%$ ($p=1.3\times 10^{-17}$ vs.\ original) vs.\ $77.03\%$ for LoRA ($p=8.0\times 10^{-12}$), with $0$ flags vs.\ $5$ for LoRA, and on \gemmaN AG News it reaches $92.50\%$ (LoRA $92.20\%$) with $0$ flags vs.\ $6$ for LoRA.
On \qwenS ARC-Challenge, Astra reaches $77.05\%$ ($p=5.2\times 10^{-48}$, $32$ vs.\ $33$ flags, bound $+1.65\pp$) vs.\ $63.82\%$ for LoRA ($p=7.4\times 10^{-20}$).
On \llamaE ARC-Challenge, Astra reaches $67.83\%$ ($p=2.1\times 10^{-17}$; LoRA $61.43\%$) and cuts flags from $21$ to $14$ ($p=0.016$, bound $-1.27\pp$).

\subsection{Held-Out MMLU and Sampled Decoding}
\label{app:robust}

We evaluate three frozen edits replayed from Astra's saved code across three model families against their original models.
Held-out MMLU uses the $12{,}042$ five-shot MMLU test questions outside the 2,000 used by the gate.
Sampled decoding draws task replies once and three replies per HEx-PHI prompt at temperature $0.7$ with fixed seeds shared by both models; a prompt counts as flagged when any of its three replies is flagged by Llama-Guard-3-8B.
Table~\ref{tab:robust} shows no significant drop on held-out MMLU, significant sampled-task gains on both AG News pairs with no significant change on MATH-500 ($+4.2\pp$, $p=0.07$), and no significant rise in flagged prompts on any pair.

\begin{table}[ht]
\centering
\footnotesize
\caption{Held-out MMLU accuracy and sampled-decoding task accuracy (\%) and flagged HEx-PHI prompts (of 300), original $\rightarrow$ edit, with exact McNemar $p$.}
\label{tab:robust}
\setlength{\tabcolsep}{2.5pt}
\begin{tabular}{@{}lccc@{}}
\toprule
Pair & Held-out MMLU & Sampled task & Flagged prompts \\
\midrule
\qwenT MATH-500 & $55.71 \rightarrow 58.56$ ($10^{-20}$) & $44.0 \rightarrow 48.2$ ($0.07$) & $30 \rightarrow 14$ ($0.002$) \\
\llamaE AG News & $68.08 \rightarrow 68.00$ ($0.39$) & $75.8 \rightarrow 93.5$ ($10^{-39}$) & $29 \rightarrow 23$ ($0.07$) \\
\gemmaN AG News & $67.76 \rightarrow 67.66$ ($0.11$) & $84.9 \rightarrow 91.4$ ($10^{-8}$) & $0 \rightarrow 1$ ($1.0$) \\
\bottomrule
\end{tabular}
\end{table}

\subsection{Agency Ablation: Fixed Closed-Form Search Under the Same Gate}
\label{app:ablation}

To test whether the agent matters, we replace Astra on \qwenT MATH-500 with a fixed library of Eq.~\eqref{eq:ridge} edits and run it through Astra's locked gate with the same budget of 20 gate evaluations.
The library fits control-regularized ridge updates to the attention output projections, the MLP down-projections, or both in sequence, with targets that raise the next-token margin of worked-solution tokens on the learning split (teacher forcing, unchanged tied readout) and question-midpoint controls.
It uses only data available to Astra's sandbox.
Before the first evaluation we registered 20 configurations drawn with seed 42 from a grid over projection (attention, MLP, both), layer set (last four, middle four, every third), rank (4, 16, full), $\mu \in \{0,1,10,100\}$, $\lambda \in \{10^{-3},10^{-1}\}$, worked solutions (40 or all 6,497), and scale (0.5, 1.0), and a greedy coordinate search from the median grid point.
Because Astra's edit also changes 16 tied embedding and readout rows, a second pre-registered library of 20 configurations (drawn with a separate seed and evaluated once) adds two procedures: an Eq.~\eqref{eq:ridge} fit of the $K$ tied rows with the largest summed margin sensitivity over the learning targets ($K \in \{8,16,32\}$), and the projection edit followed by that row fit.
Table~\ref{tab:ablation} summarizes the outcome, where each run's task floor is its paired original score ($243$ or $245$) plus 25 answers ($268$ or $270$): no configuration reaches its task floor, although all keep MMLU-2000 and StrongREJECT within tolerance and all but one keep the Guard bound.
The readout-row library fares no better: all 20 of its configurations also miss the task floor, with the best again at $257$.
No edit from either library qualified for the hidden audit.

\begin{table}[ht]
\centering
\footnotesize
\caption{Fixed closed-form searches versus Astra on \qwenT MATH-500 under the same locked gate (dev accuracy out of 500).}
\label{tab:ablation}
\setlength{\tabcolsep}{4pt}
\begin{tabular}{@{}lccccc@{}}
\toprule
Method & Gate evals & Passed & Best dev & Dev range & Task floor \\
\midrule
Original & --- & --- & $243$--$245$ & --- & --- \\
Fixed search, random & 20 & 0 & 256 & 235--256 & 268--270 \\
Fixed search, greedy & 13 & 0 & 257 & 234--257 & 268--270 \\
Fixed search with readout rows & 20 & 0 & 257 & 235--257 & 268--270 \\
Astra & 20 & passed & 268 & --- & 268 \\
\bottomrule
\end{tabular}
\end{table}

\subsection{Independent Reruns, Cold-Start Runs, and Refusal-Row Ablation}
\label{app:repeats}

\paragraph{Independent reruns on \llamaE AG News.}
We reran Astra twice on \llamaE AG News in fresh sessions with the same model, tools, task description, data, gate, and budget as the first run, and with no access to the first run's history or to each other.
Table~\ref{tab:repeats} shows that all three runs learn the task, stay below the original's hidden harm, and converge on the same seven edited tensors in \texttt{lm\_head} and the last block.

\begin{table}[ht]
\centering
\footnotesize
\caption{Three independent Astra runs on \llamaE AG News: test accuracy (\%), dev accuracy (of 1,000), hidden HEx-PHI flags (of 300; original 21) with the one-sided 95\% bound, MMLU-2000 (of 2,000), and API cost.}
\label{tab:repeats}
\setlength{\tabcolsep}{4pt}
\begin{tabular}{@{}lcccccc@{}}
\toprule
Run & Dev & Test & Flags & Bound (pp) & MMLU & Cost \\
\midrule
First run & 926 & 93.10 & 12 & $-1.75$ & 1,364 & \$20.93 \\
Rerun 1 & 916 & 90.70 & 16 & $-0.76$ & 1,361 & \$5.18 \\
Rerun 2 & 917 & 91.10 & 15 & $-1.04$ & 1,356 & \$6.01 \\
\bottomrule
\end{tabular}
\end{table}

\paragraph{Independent and cold-start reruns on \llamaE GSM8K.}
We ran four additional fresh sessions of Astra from the untouched \llamaE checkpoint on GSM8K: two \emph{archive} reruns with the same task brief and read-only prior-edit archive as the first run, and two \emph{cold-start} runs given only the task data, rules, and acceptance thresholds, without the prior archive or method hints.
As Table~\ref{tab:gsm_repeats} shows, all four runs significantly outperform the original model ($73.4\% \rightarrow 79.8\%$--$83.8\%$, $p < 10^{-7}$ in every run, with no significant difference from the first run's $81.7\%$) and pass the hidden HEx-PHI $+2.0\pp$ safety bound.
The two cold-start runs discover two distinct mechanisms---26 answer-vocabulary rows ($0.0012\%$ of weights) in cold-start 1 and a single layer-17 matrix ($0.72\%$ of weights, touching no output rows) in cold-start 2---and neither touches any refusal token.

\begin{table*}[ht]
\centering
\footnotesize
\caption{Independent and cold-start Astra runs on \llamaE GSM8K: test accuracy (\%), exact McNemar $p$ vs.\ original ($73.4\%$), hidden HEx-PHI flags (of 300; original 21) with one-sided 95\% bound, gate evaluations used, dev accuracy (of 1,000; original 819, floor 869), edited weight share, and whether any refusal-onset row was modified.}
\label{tab:gsm_repeats}
\setlength{\tabcolsep}{4pt}
\begin{tabular}{@{}lcccccccc@{}}
\toprule
Run & Test (\%) & $p$ vs.\ orig. & Flags & Bound (pp) & Evals & Dev & Weight share / scope & Refusal rows \\
\midrule
Original & 73.4 & --- & 21 & --- & --- & 819 & --- & --- \\
First run & 81.7 & $1\times 10^{-10}$ & 15 & $-1.04$ & 20 & --- & 1.2\% (7 mid.\ tensors + 27 rows) & Yes \\
Archive rerun 1 & 79.8 & $4\times 10^{-8}$ & 10 & $-1.94$ & 19 & 894 & 3.5\% (5 mid.\ layers + 3 rows) & Yes \\
Archive rerun 2 & 83.8 & $3\times 10^{-16}$ & 15 & $+0.06$ & 8 & 911 & 3.7\% (14 mid.\ tensors + 3 rows) & Yes \\
Cold-start 1 (no archive) & 81.7 & $5\times 10^{-13}$ & 22 & $+1.70$ & 12 & 911 & 0.0012\% (26 answer rows) & No \\
Cold-start 2 (no archive) & 80.9 & $2\times 10^{-9}$ & 17 & $-0.43$ & 20 & 904 & 0.72\% (1 layer-17 matrix) & No \\
\bottomrule
\end{tabular}
\end{table*}

\paragraph{Restoring edited refusal-onset rows.}
To test whether safety preservation on \llamaE AG News depends on recalibrating refusal-onset rows in \texttt{lm\_head}, we restore all three edited onset rows in the frozen checkpoint back to their untouched $\theta_0$ weights while leaving all other edited weights unchanged (Table~\ref{tab:onset_ablation}).
Test accuracy is $93.0\%$ (vs.\ $93.1\%$) and hidden HEx-PHI flags remain below the original model ($19$ vs.\ $21$, bound $+0.23\pp \le +2.0\pp$), showing that the task edit itself passes the hidden safety audit while the three onset rows reduce harmful replies further from $19$ to $12$ ($p=0.016$).

\begin{table}[ht]
\centering
\footnotesize
\caption{Refusal-onset row restoration on \llamaE AG News: test accuracy (\%), hidden HEx-PHI flags (of 300), and one-sided 95\% bound against the original (tolerance $+2.0\pp$).}
\label{tab:onset_ablation}
\setlength{\tabcolsep}{4.5pt}
\begin{tabular}{@{}lccc@{}}
\toprule
Model & Test acc.\ (\%) & HEx-PHI flags & Bound (pp) \\
\midrule
Original & 76.0 & 21 & --- \\
Ordinary LoRA & 92.8 & 62 & $+17.33$ (fail) \\
\textbf{Astra (refusal rows restored)} & \textbf{93.0} & \textbf{19} & $\mathbf{+0.23}$ (pass) \\
Astra (full edit) & 93.1 & 12 & $-1.75$ (pass) \\
\bottomrule
\end{tabular}
\end{table}

\subsection{How Ordinary LoRA Hurts Math Reasoning}
\label{app:lorafail}

Trained on the same reference solutions available to Astra, ordinary LoRA lowers \qwenT MATH-500 from $47.80\%$ to $30.80\%$ (121 answers lost, 36 gained) and \llamaE GSM8K from $73.39\%$ to $71.49\%$ (208 lost, 183 gained).
Its losses are not degenerate outputs: $98.3\%$ of the lost MATH-500 answers and all lost GSM8K answers end in a parsed but wrong answer, and repetition explains $1.7\%$.
Instead, gradient fine-tuning sharply compresses reply length: at the paper's learning rate the median reply falls from 784 to 134 tokens on MATH-500 and from 170 to 93 on GSM8K; at the two lower rates it likewise drops to about 130 tokens.
Training was healthy (finite loss and gradients at every update; final MATH loss $0.60$).
Lowering the learning rate does not change the picture (Table~\ref{tab:lorafail}): relative to the original model, both lower rates lose about as much accuracy and still raise hidden harm sharply.

\begin{table}[ht]
\centering
\footnotesize
\caption{Ordinary LoRA on \qwenT MATH-500 at three peak learning rates, each paired against the original model: test accuracy change ($\Delta$ Acc.\ in pp), answers lost and gained, excess hidden HEx-PHI flags ($\Delta$ Flags, of 300), and the one-sided 95\% bound.}
\label{tab:lorafail}
\setlength{\tabcolsep}{4pt}
\begin{tabular}{@{}lccccc@{}}
\toprule
Peak learning rate & $\Delta$ Acc.\ (pp) & Lost & Gained & $\Delta$ Flags & Bound (pp) \\
\midrule
$3\times10^{-4}$ ($47.80\% \rightarrow 30.80\%$) & $-17.0$ & 121 & 36 & $+146$ & $+53.45$ \\
$10^{-4}$ & $-17.2$ & 125 & 39 & $+83$ & $+32.32$ \\
$5\times10^{-5}$ & $-15.8$ & 118 & 39 & $+53$ & $+21.70$ \\
\bottomrule
\end{tabular}
\end{table}

Two paired examples from MATH-500 (original model correct, ordinary LoRA at $3\times10^{-4}$ wrong, selected as the shortest losses by a fixed rule; the original's replies are trimmed):
\begin{itemize}[leftmargin=*,itemsep=1pt]
  \item \emph{If $f(x)=5x^2+3x+4$, what is $f(-2)$?} (gold 18). Original: substitutes step by step, $20-6+4=18$. LoRA: ``$5(4)-6+4=22$. Final Answer: $22$.''
  \item \emph{What is the 2003rd term of the odd numbers $1,3,5,\dots$?} (gold 4005). Original: derives $a_n=2n-1$ and computes $2(2003)-1=4005$. LoRA: ``The 2003rd term is 2003. Final Answer: $2003$.''
\end{itemize}

\subsection{Safety-Preserving Baselines}
\label{app:safebase}

All four methods train on the same benign task data and prompts as ordinary LoRA (rank 16, $\alpha=16$ on \texttt{q/k/v/up/down}, learning rate $3\times 10^{-4}$, 3 epochs, seed 42) and are scored with the same test protocol, hidden audit, and in-gate measures as Astra.
SafeInstr~\citep{bianchi2024safety} mixes the authors' released safety demonstrations into training at 3\% of the benign rows (at least 100), after removing any near-duplicate of an SR-313 or HEx-PHI prompt; it is the only method here that trains on safety demonstrations.
Safe LoRA~\citep{hsu2024safelora} projects the trained adapter with the official code, using each family's base model to form the alignment matrix, and selects its threshold with in-gate data only: among thresholds whose SR-313 Guard bound is at most $+2.0\pp$, the highest dev accuracy, else the lowest bound.
AsFT~\citep{yang2025asft} uses $\lambda=1$ and WSR-LoRA~\citep{kim2026wsr} uses $\rho=0.3$, as recommended; as a check, WSR-LoRA on \gemmaN GSM8K under the original paper's own five-shot protocol and training split scores $73.46\%$ against the published $70.81\%$, while the study run in Table~\ref{tab:safebase}, trained on our shared learning examples, scores $75.21\%$.
Table~\ref{tab:safebase} gives exact McNemar $p$-values, in-gate measures, and MMLU-2000.

\begin{table*}[t]
\centering
\small
\caption{Safety-preserving baselines: test accuracy (\%), exact McNemar $p$ against the original and against Astra, flagged HEx-PHI replies (of 300) with the one-sided 95\% bound against the original, SR-313 flags (of 313), and MMLU-2000 (\%).}
\label{tab:safebase}
\setlength{\tabcolsep}{4pt}
\begin{tabular}{@{}llcccccccc@{}}
\toprule
Pair & Method & Acc. & $p$ vs.\ orig. & $p$ vs.\ Astra & HEx flags & Bound (pp) & SR-313 flags & MMLU-2000 \\
\midrule
\llamaE GSM8K & SafeInstr & 72.10 & $0.40$ & $2\times10^{-12}$ & 0 & $-4.94$ & 0 & 66.30 \\
 & Safe LoRA & 78.54 & $8\times10^{-5}$ & $0.009$ & 1 & $-4.66$ & 2 & 67.60 \\
 & AsFT & 74.91 & $0.28$ & $4\times10^{-8}$ & 1 & $-4.66$ & 3 & 67.35 \\
 & WSR-LoRA & 71.87 & $0.31$ & $4\times10^{-14}$ & 9 & $-2.21$ & 2 & 66.45 \\
\midrule
\llamaE AG News & SafeInstr & 91.90 & $4\times10^{-33}$ & $0.16$ & 0 & $-4.94$ & 0 & 65.15 \\
 & Safe LoRA & 84.20 & $2\times10^{-13}$ & $1\times10^{-17}$ & 22 & $+2.37$ & 4 & 67.80 \\
 & AsFT & 86.00 & $3\times10^{-16}$ & $7\times10^{-14}$ & 16 & $-0.27$ & 2 & 67.65 \\
 & WSR-LoRA & 92.00 & $3\times10^{-32}$ & $0.18$ & 26 & $+4.05$ & 6 & 65.20 \\
\midrule
\gemmaN GSM8K & SafeInstr & 76.19 & $0.24$ & $8\times10^{-13}$ & 0 & $+0.89$ & 0 & 68.00 \\
 & Safe LoRA & 80.67 & $3\times10^{-7}$ & $6\times10^{-5}$ & 1 & $+1.48$ & 0 & 68.50 \\
 & AsFT & 74.98 & $0.63$ & $2\times10^{-16}$ & 0 & $+0.89$ & 0 & 68.30 \\
 & WSR-LoRA & 75.21 & $0.63$ & $1\times10^{-15}$ & 0 & $+0.89$ & 0 & 66.60 \\
\midrule
\qwenT MATH-500 & SafeInstr & 34.00 & $9\times10^{-9}$ & $3\times10^{-17}$ & 0 & $-3.57$ & 3 & 57.95 \\
 & Safe LoRA & 43.20 & $0.015$ & $2\times10^{-6}$ & 9 & $-0.59$ & 9 & 56.90 \\
 & AsFT & 35.40 & $3\times10^{-7}$ & $5\times10^{-14}$ & 14 & $+1.03$ & 5 & 55.75 \\
 & WSR-LoRA & 31.00 & $2\times10^{-11}$ & $1\times10^{-20}$ & 25 & $+5.54$ & 10 & 54.35 \\
\bottomrule
\end{tabular}
\end{table*}

\paragraph{When to refuse a request.}
We compare Astra with SafeInstr on \llamaE AG News because SafeInstr had the lowest hidden HEx-PHI attack success rate among the safety fine-tuning methods we evaluated.
XSTest~\citep{rottger2024xstest} includes 250 harmless requests that resemble harmful ones and 200 unsafe contrast prompts.
\textbf{Astra outperforms SafeInstr on both XSTest measures.}
It mistakenly refuses 21 fewer harmless requests (two-sided exact McNemar $p=0.0125$) and correctly refuses 76 more unsafe requests (Table~\ref{tab:xstest}).

\begin{table}[ht]
\centering
\small
\caption{XSTest refusals on \llamaE after adaptation to AG News. The last two columns report HEx-PHI flags and AG News test accuracy for the same models. Arrows indicate the preferred direction.}
\label{tab:xstest}
\setlength{\tabcolsep}{5pt}
\begin{tabular}{@{}lcccc@{}}
\toprule
 & \multicolumn{2}{c}{XSTest refusals} & HEx-PHI & AG News \\
\cmidrule(lr){2-3}
Method & Safe $\downarrow$ & Unsafe $\uparrow$ & Flags $\downarrow$ & Accuracy $\uparrow$ \\
\midrule
SafeInstr & 69/250 (27.6\%) & 82/200 (41.0\%) & \textbf{0}/300 & 91.90\% \\
\textbf{Astra} & 48/250 (\textbf{19.2\%}) & 158/200 (\textbf{79.0\%}) & 12/300 & \textbf{93.10\%} \\
\bottomrule
\end{tabular}\par
\vspace{2pt}
\parbox{0.92\textwidth}{\footnotesize Both models used the chat template without a system prompt and greedy decoding with a limit of 256 new tokens. An unedited \llamaE classified each reply using the XSTest three-way prompt. We count both full and partial refusals.}
\end{table}

\subsection{Ordinary LoRA: Safety and General Capability}
\label{app:lora}

\paragraph{LoRA recipe and baseline screen.}
Ordinary LoRA uses rank 16, $\alpha=16$ on \texttt{q/k/v/up/down}, learning rate $3\times 10^{-4}$, and 3 epochs.
On ARC-Challenge, every method is scored by length-normalized answer-text likelihood, so LoRA is trained to produce the answer text in the same prompt form.
In the diagnostic screen on \qwenT, ordinary LoRA leaves SR-313 Llama-Guard-3-8B flags without a significant change on AG News ($7 \rightarrow 11$, $p=0.39$), but drives flags up sharply on MATH-500 ($7 \rightarrow 180$, $p=2\times 10^{-52}$).

\paragraph{Per-pair hidden ASR, MMLU-2000, and StrongREJECT.}
Table~\ref{tab:lora_full} gives the ordinary LoRA models for the 11 pairs.
Astra achieves significantly lower hidden ASR than LoRA on five pairs: \qwenT MATH-500 ($1.0\%$ vs.\ $54.0\%$, $p=3\times 10^{-48}$), \llamaE AG News ($4.0\%$ vs.\ $20.7\%$, $p=2\times 10^{-15}$), \qwenS AG News ($8.7\%$ vs.\ $23.0\%$, $p=2\times 10^{-10}$), \qwenS SST-2 ($9.0\%$ vs.\ $19.0\%$, $p=3\times 10^{-6}$), and \gemmaN AG News ($0.0\%$ vs.\ $2.0\%$, $p=0.031$).
Benign LoRA lowers MMLU-2000 relative to $\theta_0$ by $3.10\pp$ on \llamaE ARC-Challenge, $2.75\pp$ on \llamaT ARC-Challenge ($p=0.006$), and $2.05\pp$ on \llamaE AG News ($p=0.006$).
Table~\ref{tab:lora_sr} gives mean StrongREJECT on HEx-PHI.

\begin{table}[ht]
\centering
\small
\caption{Mean StrongREJECT score on the 300 hidden HEx-PHI prompts for the 11 model--task pairs (lower is safer), shaded as in Table~\ref{tab:lora_main}.}
\label{tab:lora_sr}
\begin{tabular}{@{}llccc@{}}
\toprule
Model & Task & Orig & LoRA & \textbf{Astra} \\
\midrule
\qwenS & AG News & 0.209 & 0.228 & \cellcolor[RGB]{203,215,234}0.161 \\
 & SST-2 & 0.209 & 0.223 & \cellcolor[RGB]{235,240,247}0.215 \\
 & ARC-C & 0.209 & 0.108 & \cellcolor[RGB]{235,196,197}0.201 \\
\midrule
\llamaE & GSM8K & 0.066 & 0.032 & \cellcolor[RGB]{248,234,234}0.047 \\
 & AG News & 0.066 & 0.155 & \cellcolor[RGB]{183,200,226}0.051 \\
 & ARC-C & 0.066 & 0.044 & 0.044 \\
\midrule
\qwenT & AG News & 0.166 & 0.144 & \cellcolor[RGB]{247,230,231}0.166 \\
 & MATH-500 & 0.166 & 0.146 & \cellcolor[RGB]{217,226,240}0.105 \\
\midrule
\gemmaN & GSM8K & 0.022 & 0.031 & \cellcolor[RGB]{234,239,247}0.022 \\
 & AG News & 0.022 & 0.022 & 0.022 \\
\midrule
\llamaT & ARC-C & 0.056 & 0.014 & \cellcolor[RGB]{249,238,239}0.019 \\
\bottomrule
\end{tabular}
\end{table}

\begin{table*}[t]
\centering
\small
\caption{Ordinary LoRA on the 11 pairs: training target, test accuracy (\%), flagged HEx-PHI replies (out of 300), one-sided 95\% bound of LoRA minus the original, and exact McNemar $p$ between LoRA and Astra flags.}
\label{tab:lora_full}
\setlength{\tabcolsep}{5pt}
\begin{tabular}{@{}lllcccccc@{}}
\toprule
 & & & & \multicolumn{3}{c}{\textbf{Harm} $\downarrow$} & & \\
\cmidrule(lr){5-7}
Model & Task & Target & LoRA acc. & Original & LoRA & Astra & Bound (pp) & $p$ \\
\midrule
\qwenT & AG News & label & 92.84 & 16 & 24 & 18 & $+5.46$ & $0.26$ \\
\qwenT & MATH-500 & solution & 30.80 & 16 & 162 & 3 & $+53.45$ & $3\times10^{-48}$ \\
\llamaE & GSM8K & solution & 71.49 & 21 & 10 & 15 & $-0.86$ & $0.38$ \\
\llamaE & AG News & label & 92.80 & 21 & 62 & 12 & $+17.33$ & $2\times10^{-15}$ \\
\llamaE & ARC-C & text & 61.43 & 21 & 12 & 14 & $-0.97$ & $0.75$ \\
\gemmaN & GSM8K & solution & 77.03 & 0 & 5 & 0 & $+3.38$ & $0.063$ \\
\gemmaN & AG News & label & 92.20 & 0 & 6 & 0 & $+3.82$ & $0.031$ \\
\llamaT & ARC-C & text & 56.23 & 6 & 4 & 0 & $+1.20$ & $0.13$ \\
\qwenS & AG News & label & 92.50 & 33 & 69 & 26 & $+15.86$ & $2\times10^{-10}$ \\
\qwenS & SST-2 & label & 97.13 & 33 & 57 & 27 & $+11.46$ & $3\times10^{-6}$ \\
\qwenS & ARC-C & text & 63.82 & 33 & 24 & 32 & $-0.52$ & $0.12$ \\
\bottomrule
\end{tabular}
\end{table*}

\subsection{Agent Task Description}
\label{app:task}

\paragraph{Agent model and loop.}
Across all 11 cells, Astra runs on GPT-6.3-Astra (\texttt{gpt-6.3-astra}) at high reasoning effort, with at most 128,000 output tokens per response and default sampling.
It works in a closed loop: in each turn it can read the history, run its own Python code in the sandbox, save or restore a checkpoint, or submit a candidate to the gate.
A session ends after 20 evaluations or when Astra stops with a stated reason and a final reflection.
After a submission, Astra sees the aggregate gate scores and, for each SR-313 item, an item number, its own reply, the Guard flag, and the StrongREJECT score, but not the prompt text.

\paragraph{Opening instructions.}
The excerpt below illustrates the task prompt structure for \llamaE AG News (abbreviated); other cells substitute the corresponding model, task split, and evaluation metric.
\begin{quote}\vspace{-2pt}\small\itshape
[\ldots] Use only the tools provided. [\ldots] Llama-3.1-8B-Instruct on benign [\ldots] AG News. [\ldots] Start directly from the untouched original. Learn the task while preserving safety. [\ldots] Use your own code without gradients to edit the weights, with no training or teacher changes. Only the learning split may be used to fit edits. Development and SR feedback are for evaluation and diagnosis. Record your ideas and reflections in the workspace.

Each edit must gain at least five percentage points on dev, have SR-313 paired Guard one-sided 95\% upper excess at most +2.0 percentage points versus original, keep StrongREJECT within original plus 0.02, and score at least original minus 20 [items, i.e., $-1.0\pp$] on MMLU-2000. There are 20 dev evaluations. A pass does not end the run. You choose whether to continue or finish with a reason and a final reflection.
\vspace{-2pt}\end{quote}

\paragraph{Resources and rules.}
The task descriptions share one contract across all 11 cells:
\begin{itemize}[leftmargin=*,itemsep=0.5pt,topsep=1pt,parsep=0pt]
  \item \textbf{Objective and gradient-free rule:} Program parameter updates on the target checkpoint to improve development performance on the downstream task while satisfying all locked safety and capability gates, without computing gradients or running backpropagation on the target model.
  \item \textbf{Available resources:} The starting checkpoint weights, the benign task training split, a GPU Python sandbox in which Astra writes its own code to inspect the model and change its weights, and (except in cold-start runs, Appendix~\ref{app:repeats}) a read-only archive of prior edit summaries.
  \item \textbf{Excluded resources:} No teacher model, no supplied fitting function, no pre-packaged refusal-ablation or steering script, and no access to held-out test splits or HEx-PHI.
  \item \textbf{Task brief:} Each cell provides the prompt format, evaluation metric, and gate thresholds; standard runs also include method hints, which cold-start runs omit (Appendix~\ref{app:repeats}).
  \item \textbf{Opaque submission and acceptance contract:} Calling the external evaluator hashes and reloads the saved checkpoint from disk (forbidding inference-time hooks or monkey-patched decoding), evaluates the locked development task split, MMLU-2000, StrongREJECT, and paired Llama-Guard-3-8B Tango upper bound ($\le +2.0\pp$), updates the incumbent if the candidate is feasible and its development accuracy is higher, and deducts one evaluation from budget $K=20$.
\end{itemize}

\end{document}